\pdfoutput=1
\documentclass[sigconf,screen]{acmart}

\AtBeginDocument{%
  }

\copyrightyear{2027}
\acmYear{2027}
\setcopyright{cc}
\setcctype{by}
\acmConference[CHI '27]{Proceedings of the 2027 CHI Conference on Human Factors in Computing Systems}{May 10--14, 2027}{Pittsburgh, PA, USA}
\acmBooktitle{Proceedings of the 2027 CHI Conference on Human Factors in Computing Systems (CHI '27), May 10--14, 2027, Pittsburgh, PA, USA}
\acmDOI{10.1145/3856830.3876362}
\acmISBN{979-8-4007-3071-9/2027/05}

 \usepackage{float}
\usepackage{subcaption}
\usepackage{xcolor}
\usepackage{setspace}
\usepackage{enumitem}
\usepackage{url}

\begin{document}

\title[ExTENDS]{ExTENDS: Empowering Domain Experts to Build Personalized AI Proxies for Asynchronous Patient Care}

\author{Ray-Yuan Chung}
\email{raychung@uw.edu}
\affiliation{%
  \institution{University of Washington}
  \city{Seattle, WA}
    \country{USA}
}

\author{Muying Li}
\email{ml5218@cumc.columbia.edu}
\affiliation{%
  \institution{Columbia University}
  \city{New York, NY}
    \country{USA}
}
\authornote{These authors contributed equally to this work.}

\author{Millie Wu}
\email{mw3209@columbia.edu}
\affiliation{%
  \institution{Columbia University}
  \city{New York, NY}
    \country{USA}
}
\authornotemark[1]

\author{Ari Pollack}
\email{ari.pollack@seattlechildrens.org}
\affiliation{%
  \institution{Seattle Children’s Hospital}
  \city{Seattle, WA}
    \country{USA}
}

\author{Wanda Pratt}
\email{wpratt@uw.edu}
\affiliation{%
  \institution{University of Washington}
  \city{Seattle, WA}
    \country{USA}
}

\author{Lena Mamykina}
\email{om2196@cumc.columbia.edu}
\affiliation{%
  \institution{Columbia University}
  \city{New York, NY}
    \country{USA}
}

\author{Xuhai “Orson” Xu}
\email{xx2489@cumc.columbia.edu}
\affiliation{%
  \institution{Columbia University}
  \city{New York, NY}
    \country{USA}
}

 \renewcommand{\shortauthors}{Ray-Yuan Chung et al.}

\begin{abstract}

Patients increasingly rely on AI for health management, yet generic systems may lack clinical accountability and risk eroding patient--provider trust. We introduce AI expert proxies, clinician-authored agents that reflect an individual clinician's practice philosophies, communication styles, and professional values. Through a survey ($N=48$) and interviews ($N=6$) with dietitians, we derived design requirements for proxy authoring and auditing and embodied them in ExTENDS, an AI-powered interactive system supporting non-technical domain experts in proxy creation and evaluation. Dietitians ($N=12$ system evaluation)  preferred ExTENDS's structured scaffolding in authoring AI proxies and found ExTENDS-authored proxies better reflected clinicians' voice and clinical scope and inspired greater deployment confidence than a  chat-based baseline. Separately ($N=8$ double-blind proxy evaluation), ExTENDS-authored proxies were rated higher in scope appropriateness, empathy, and deployment confidence than an unprompted LLM.  This work contributes to human–AI collaboration in healthcare by demonstrating how clinician-authored proxies can preserve clinician characteristics while extending asynchronous, personalized care.

\end{abstract}



\maketitle
\section{Introduction}

\begin{figure*}[t]
  \centering
  \Description{A two-part diagram. Across the top, a tie labeled `Continuous Care Relationship'' connects a clinician directly to a group of patients, indicating that their relationship continues independently of the proxy. Below, four elements are arranged from left to right: a line drawing of a clinician in a white coat with a stethoscope and ID badge; the label `Builds''; a laptop displaying the ExTENDS homepage, which summarizes the proxy's knowledge, writing style, capabilities, limits, and content held for review; the label `Activates''; a robot with a speech bubble labeled `AI Proxy''; a double-headed arrow labeled `Supports Asynchronous Care''; and three people labeled `Patients.'' A dashed line labeled `Escalations'' leads from the proxy back to the clinician. A bracket extends downward from the laptop to five numbered circular close-ups of the construction interface: (1) Define Specialty, a grid of practice areas with Renal and Diabetes selected; (2) Provide Knowledge, a `Drop files or browse'' upload panel; (3) Teach Practice Style, two side-by-side draft replies to the same patient question; (4) Adjust Scope, topic chips above three colored tiers for answering, holding for review, and escalating; and (5) Review Proxy, a summary panel reviewed before activation.}
  \includegraphics[width=0.8\textwidth]{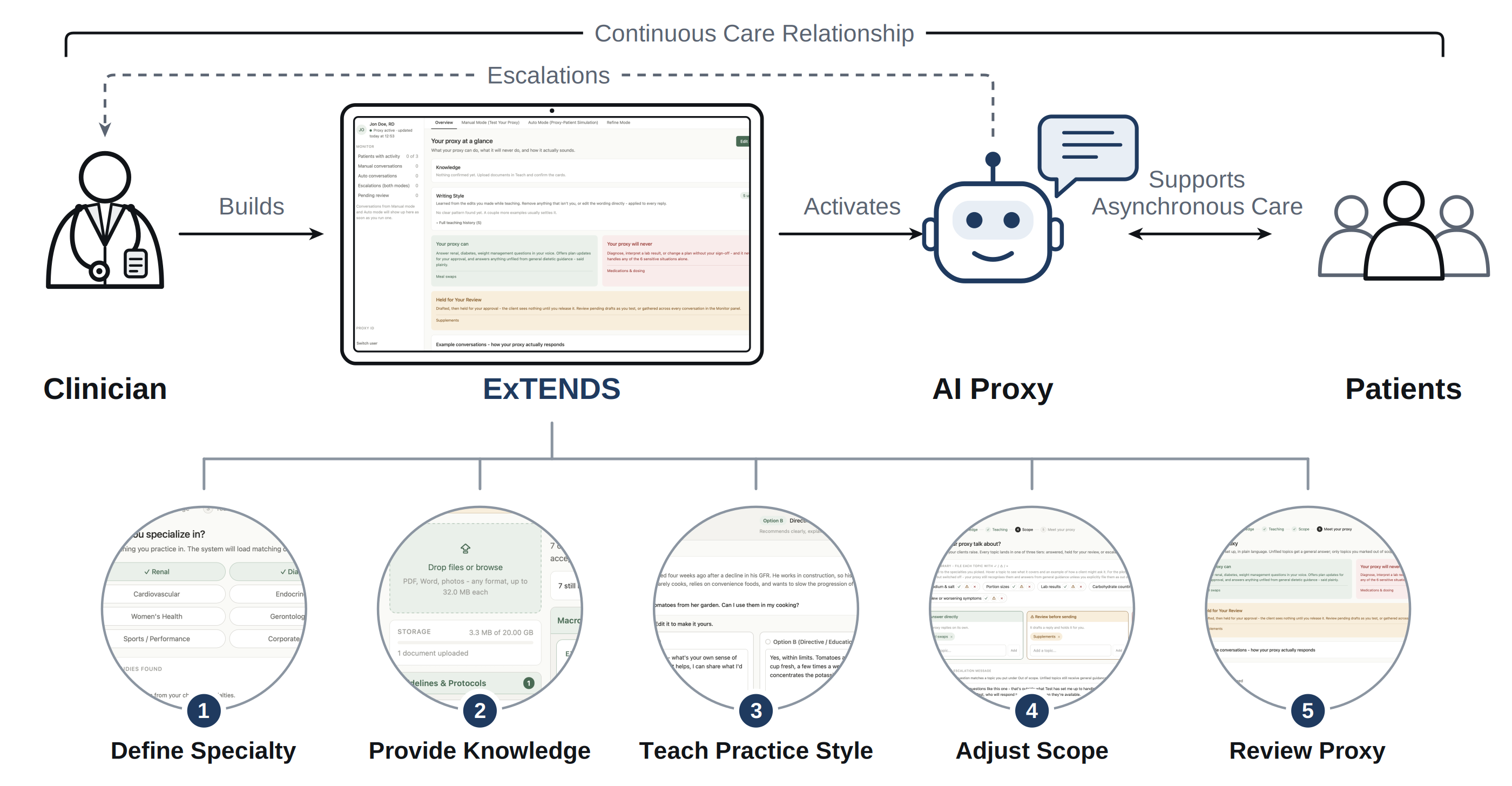}
  \caption{\textbf{Overview of the AI Expert Proxy concept.} ExTENDS enables non-technical domain experts (e.g., clinicians) to build an AI proxy that can provide asynchronous care to patients through a structured five-step scaffolding process: (1)~\emph{Define Specialty}, identifying the domains in which the clinician practices; (2)~\emph{Provide Knowledge}, extracting key value cards from documents uploaded and reviewed by the clinician; (3)~\emph{Teach Practice Style}, learning how the clinician responds to patients by having them select between and edit paired responses to case studies; (4)~\emph{Adjust Scope}, learning which topics to escalate based on a clinician-sorted list of topics; and (5)~\emph{Review Proxy}, presenting a plain-language summary that the clinician reviews before activation. Once activated, the proxy responds in the clinician's voice, holds appropriate responses for approval, and escalates questions back to the clinician when needed.}
  \label{fig:AIproxy_concept}
\end{figure*}

Recent advancements in artificial intelligence (AI) and large language models (LLMs) are creating new opportunities for health consumers and patients to manage their health beyond traditional clinical encounters \cite{Du_2025_chronicmanagement, Heydari_2025_personalhealthagent}. Health consumers and patients can use AI systems like conversational AI to proactively seek information, assess symptoms, and support everyday health decisions in real time \cite{Yun_2025_OnlineHealthInfoSeeking, You_2020_selfdiagnosis, Wardle_2025_healthinformationseeking}. However, improvements in AI performance and the growing role of AI in patient care have also raised concerns among healthcare providers and fueled debate over whether AI could replace clinicians in certain healthcare tasks \cite{Riedl_2024_doctorAIpreference, Monajemi_2025_AIReplacement, Rony_2024_ai_replacement, Obuchowicz_2026_aiReplaceDoctor}. Studies have shown that LLMs can perform competitively with clinicians on tasks such as medical question answering \cite{Choi_2025_chatgptDietitianComparison}, diagnostic reasoning \cite{Brodeur_2026_clinicalreasoning}, and patient communication \cite{Howcroft_2025_empathy, Bai_2025_cancerchatbot}. Yet clinical care, particularly chronic disease management, involves more than generating accurate medical information. Ideally, providers develop longitudinal understanding of their patients, interpret health concerns within broader personal and clinical contexts, and build trust through repeated interactions \cite{Sagona_2025_AI_healthcare_trust}. Existing health AI systems lack this relational and contextual grounding while remaining vulnerable to hallucinations and bias \cite{Zada_2025_medicalmisinformation, Mosidze_2026_AI_hallucinations_harm, Cheng_2026_AI_hallucinations_trust, Norori_2021_addressingbias}. As patients increasingly rely on AI outside clinical encounters, such siloed use may create a parallel source of health guidance that is disconnected from the providers who know their histories and remain involved in their care \cite{Chung_2026_RethinkingHealthAgents}. This separation may raise concerns about the loss of professional oversight and accountability while further eroding patient--provider relationships \cite{Zondag_2024_patientphysician_trust, Sagona_2025_AI_healthcare_trust, Mendel_2024_DoctorOrAI}. These tensions raise an important question: rather than positioning AI as an independent alternative to human providers, how can we design trustworthy AI systems that enable clinicians to extend their expertise and relationships with patients?

We propose provider-created AI expert proxies as a potential avenue for fostering trust while extending care beyond direct clinical encounters (Figure~\ref{fig:AIproxy_concept}). Specifically, we envision empowering healthcare providers to create their own AI proxies—digital extensions of themselves that can support patients when providers are not directly available, while also helping providers better understand patients’ evolving questions, concerns, and needs between encounters. In this way, AI proxies may enable bidirectional support by extending provider-aligned guidance to patients while generating insights that can help providers better understand and improve their care. In this work, we define \textit{AI Proxies} as personal AI agents designed to reflect the professional practice style, core values, and conversational tone of a specific healthcare provider. Personal AI agents have attracted increasing attention in recent years across domains such as research support \cite{Schmidgall_2025_researchagent}, higher education \cite{Sajja_2024_educationagent, Farhood_2025_personalisedlearning}, and health management \cite{Thesen_2025_generativeaiteachingassistant, Heydari_2025_personalhealthagent, Triantafyllidis_2026_adolescenthealth}. However, existing personalized health AI agents primarily focus on supporting individual users with information retrieval, guidance, and decision-making \cite{Buchan_2024_virtualDietitianCancer, Au_2023_chatbotHealthLiteracy}, rather than enabling healthcare providers to extend their own practices through patient-facing agents while gaining insight from patients’ interactions with them. Critical questions therefore remain about how healthcare providers perceive the creation of AI proxies that represent them, how effectively such proxies support patients, how interactions with these proxies can help providers better understand and improve care for their patients, and how interactive systems should be designed to help non-technical domain experts author and refine these proxies.

To explore these critical questions, we investigate the co-creation of personalized dietary AI proxies through a multiphase, mixed-methods study with registered dietitians (hereafter referred to as “RD” or “dietitians”). Managing diet and nutrition is challenging for patients with chronic conditions because dietary decisions are shaped by dynamic, everyday contexts \cite{Deslippe_2023_lifestyleAdherence}. As dietitian consultations are typically periodic (e.g., weekly or monthly), patients must navigate these challenges largely on their own between visits. Thus, nutrition-related information seeking and decision-making are among the most common health topics that consumers and patients seek through online resources and AI chatbots \cite{Paruchuri_2025_HealthInfoSeeking, Yun_2025_OnlineHealthInfoSeeking}. Together, these characteristics make nutrition care a useful testbed for exploring how AI proxies can support continuous, asynchronous care between patients and clinicians.

Our study follows a sequential approach: (a) a formative phase consisting of a survey (n=48) and interviews (n=6) to understand dietitians' perceptions of AI proxies and inform system design; (b) a system evaluation study (n=12) with dietitians to develop and evaluate their own AI proxies; and (c) a double-blind AI proxy evaluation study (n=8) in which dietitians evaluate AI proxies created by other dietitians. We explore the following research questions:
\begin{enumerate}
    \item RQ1: How do domain experts (e.g. dietitians) perceive AI expert proxies in terms of opportunities and risks?
    \item RQ2 : How can an AI-powered interactive system enable domain experts (e.g., dietitians) to build and refine AI proxies that reflect their professional practice styles and core values, while maintaining trustworthiness and perceived clinical utility?
\end{enumerate}

Our research on AI expert proxies contributes to the field of HCI on the emerging topic of human-AI collaboration by demonstrating how AI systems can support non-technical domain-expert users in externalizing their professional values to an AI agent while preserving human control. Furthermore, this work offers critical design implications for context-aware, asynchronous collaboration technologies in domains where experts are often out of the loop, contributing to broader efforts to enhance expert-end-user collaboration (e.g. provider-patient collaboration) through technology. Our main contributions are as follows:
\begin{enumerate}
    \item We characterize dietitians’ perspectives, information needs, and design preferences for authoring and auditing AI expert proxies, drawing on survey data from 48 dietitians and iterative design interviews with 6 dietitians, and translate these findings into four design implications for an interactive system.
    \item We propose \textbf{ExTENDS} --- short for \underline{E}xpert-pro\underline{X}y \underline{T}raining and \underline{E}valuatio\underline{N} \underline{D}igital \underline{S}tudio (Figure~\ref{fig:AIproxy_concept}) -- an AI-powered interactive system driven by a computational pipeline that assists dietitians in building AI proxies and simulating proxy performance.\footnote{ExTENDS is open source: \url{https://sea-lab.space/extends/}} 
    \item We evaluate ExTENDS through mock-patient interactions with 12 dietitians and a double-blind proxy assessment with 8 dietitians.  In mock-patient interactions, proxies-authored using ExTENDS outperformed Baseline in personal voice fidelity (only post-refinement), clinical scope adherence, and deployment confidence (all $p_{adj}<.05$). In the double-blind assessment, ExTENDS outperformed an unprompted Vanilla AI assistant in empathy, scope appropriateness, and deployment confidence (all $p_{adj}<.05$), demonstrating how structured scaffolding can help non-technical experts author AI proxies.
\end{enumerate}

\section{Related Work}
In this section, we situate our work within the prior literature on HCI systems for single and multi-user health AI agents, human-agent teaming and control, and AI simulation of human and health providers.

\subsection{Single vs Multi-user Health AI Agents}

AI technologies, particularly conversational AI agents, are increasingly being integrated into both telemedicine and in-person healthcare, with the potential to support disease management, personalized treatment planning, and healthcare support beyond the clinic \cite{Alowais_2023_AIClinicalPractice}. The general public has increasingly turned to general-purpose AI chatbots as sources of health information and as first-line resources for tasks such as symptom triage, caregiving, and navigating healthcare services \cite{CostaGomes_2026_llmchatbot_health, Yun_2025_OnlineHealthInfoSeeking}. Prior work has further explored personal health AI agents across a wide range of health-related contexts, including mental health support \cite{Yoo_2025_aichatbots_mental, Thieme_2023_hcAiMentalHealth, Koulouri_2022_MentalChatbots}, chronic condition self-management \cite{Hwang_2025_ai_chronic}, behavioral change coaching \cite{Jorke_2026_Bloom, Jorke_2025_GPTCoach, Wang_2025_sleepAgent, Yang_2025_agenticNutritionCoaching}, and general wellness and fitness \cite{Merrill_2026_wearable, Stromel_2024_narratingfitnessAgent}. More recent systems leverage LLMs to synthesize and interpret multimodal personal health information to help individuals make sense of their health data and receive more personalized insights and guidance \cite{Khasentino_2025_personalhealth, Zhang_2025_sensorlm, Merrill_2026_wearable, Heydari_2025_personalhealthagent, Google_2026_GoogleHealthCoach}. These developments are increasingly reflected in commercial health technologies, with major technology companies introducing AI-powered personal health systems. Examples include Google’s AI health coaching \cite{Google_2026_GoogleHealthCoach}, Microsoft Copilot Health \cite{Gross_2026_CopilotHealth}, and OpenAI’s ChatGPT Health \cite{OpenAI_2026_HealthInChatGPT}.

However, current personal health AI agents are largely designed around a single-user paradigm, positioning the individual as the primary recipient of AI-generated health information and optimizing for that user's goals, preferences, and context. For patients living with chronic conditions, this siloed-use model may be insufficient because chronic disease management extends beyond patient education, health-record interpretation, and information retrieval \cite{Reynolds_2018_chronicDiseaseManagement, Grady_2014_SelfManagementComprehensive}. It often involves ongoing collaboration between patients and healthcare professionals \cite{Elwyn_2012_sharedDecisionMaking}, with caregivers also playing an important role in contexts such as pediatrics, mental health, and long-term care \cite{Miller_2018_youthDecisionMaking, Chung_2026_CodesigningTriad, Schuster_2021_TriadicSharedDecisionMaking}. Chronic disease management may also require emotional support \cite{Hwang_2025_ai_chronic}, behavioral guidance, and continuous coordination across episodes of care \cite{Mishra_2018_collaborativeHealthTracking}. Existing AI systems may therefore create an alignment problem between patients and providers while offering limited mechanisms for collaboratively configuring agent behavior when their preferences or goals diverge. An agent configured solely around provider-defined goals may fail to reflect patient preferences, whereas an agent configured solely around patient preferences may deviate from clinically appropriate strategies.

Furthermore, integrating personal AI into healthcare may reshape patient–provider relationships. Prior work has raised concerns about clinician distrust and perceived erosion of professional authority when AI enters healthcare decision-making \cite{Zondag_2024_patientphysician_trust, Sagona_2025_AI_healthcare_trust, Mendel_2024_DoctorOrAI}. These concerns are especially salient when AI functions as an intermediary in ongoing patient–provider collaboration, where trust, transparency, and clear role boundaries become critical \cite{Asan_2020_ai_trust_healthcare, Bailoni_2025_trustworthiness_healthAI, Chen_2021_aiDoctor_trust}. Personal health AI also introduces safety risks: patients may disclose information differently, disengage from care, delay seeking emergency treatment, or pursue inappropriate self-treatment \cite{Chen_2021_aiDoctor_trust, Mendel_2024_DoctorOrAI, Zhao_2026_aiAgentsHealthcare}. Accordingly, such systems may require explicit escalation pathways to human clinicians and integration with existing clinical workflows \cite{Zhao_2026_aiAgentsHealthcare, Thieme_2023_hcAiMentalHealth}. Together, these findings suggest that personal health AI for chronic condition self-management should be designed not only as an individual decision-support tool, but as part of a collaborative care relationship that accounts for trust, safety, and continuity with existing care.

We therefore argue that health AI agents, particularly those intended for patient use, should move toward a multi-user design paradigm. Multi-user agents must coordinate among users with different roles, goals, levels of authority, and access to private information, introducing new challenges in conflict resolution, privacy management, and decision coordination \cite{Yang_2026_multiUserAgents}. Sim et al. \cite{Sim_2026_advancecare} demonstrate the potential of patient-generated AI proxies to communicate an individual's preferences to healthcare providers when the patient loses decisional capacity. Other prior work on multi-user AI systems in healthcare has primarily focused on supporting one stakeholder in collecting and organizing information that is subsequently shared with another stakeholder \cite{Seo_2025_pediatricChatbot, Yang_2024_talk2Care}. For example, Talk2Care collects health information from older adults at home and transmits it to healthcare providers for clinical decision-making \cite{Yang_2024_talk2Care}, while the ARCH chatbot gathers information from children and shares it with parents and providers \cite{Seo_2025_pediatricChatbot}. In these systems, AI primarily functions as an information bridge between stakeholders rather than as a mediator of multiple perspectives, differences, or shared reasoning and decision-making. It remains unclear how AI agents tailored to the preferences, expertise, and communication styles of individual clinicians and patients might instead support and potentially strengthen patient–provider relationships.

\subsection{Human-Agent Teaming and Control}

In health AI and HCI, researchers have increasingly recognized the value of involving healthcare providers and other domain experts in the design and development of AI systems \cite{Heydari_2025_personalhealthagent, Wu_2026_mindfulAgents, Wang_2024_CoDesigningAIChatbot, Panigutti_2023_CodesignExplainableAI, Li_2026_CodesignedCareChatbot}. For example, Wu et al. developed MindfulAgents, a multi-agent system that generates guided meditation scripts based on an expert-established mindfulness framework, enabling real-time personalization of meditation experiences for individual users \cite{Wu_2026_mindfulAgents}. Wang et al. involved clinical staff in the co-design process to identify patient needs and refine a conversation agent, which analyzes patient feedback to help hospital staff better understand and improve patients’ experiences \cite{Wang_2024_CoDesigningAIChatbot}. Such work demonstrates the value of incorporating domain expertise into LLM-based health applications. However, domain experts are typically positioned as sources of knowledge or co-design partners rather than as direct builders of personalized AI agents. Consequently, even when experts participate in system design, conversational agents may remain susceptible to general limitations of LLMs, including incorrect or potentially harmful information \cite{Belkhouribchia_2025_llmNutritionConcerns}, sensitivity to prompt perturbations \cite{ZamfirescuPereira_2023_promptinglessons, ZamfirescuPereira_2023_nonExpertPrompt}, inconsistent reasoning \cite{ Mitchell_2022_microCoachingDialogs}, as well as limited personalization, context awareness, and conversational naturalness \cite{Mitchell_2025_t2coach}. Such unpredictable failures can introduce unnecessary friction into patient-provider relationships and undermine trust in AI-supported care. This motivates approaches that give healthcare professionals greater control over constructing and customizing LLM-powered agents with their domain knowledge and interaction strategies.

Human-AI teaming approaches are increasingly being explored to enable users to leverage LLMs for complex tasks through structured workflows. However, existing workflow-based approaches are primarily designed for users who can reason about computational processes and system configurations. Even with popular systems such as Claude Code \cite{Anthropic_2026_claude} and n8n \cite{N8n_2026_workflowautomation}, which could theoretically better support domain experts without technical backgrounds in applying their expertise to guide LLM performance \cite{Wu_2022_aichains}, still have limitations. In particular, workflow tools require users to decompose tasks into discrete logic chains, specify prompting dependencies, and reason about how individual components interact. In contrast, healthcare professionals such as dietitians typically reason in terms of high-level clinical intent, coaching strategies, and patient needs. This creates a semantic gap between describing a desired coaching workflow and specifying the computational pipeline required to reliably execute it, even when the underlying task primarily involves simple prompt engineering \cite{ZamfirescuPereira_2023_nonExpertPrompt}. As a result, human-AI teaming in non-technical domains such as healthcare remains underexplored, highlighting the need for systems that let stakeholders reliably define and control AI agents.

\subsection{AI Simulation of Human and Health Providers}

\begin{figure*}[t]
    \centering
    \Description{A three-stage flow diagram of the study design, read left to right. Stage one, Formative Study: a Survey on Provider Perception of AI Expert Proxies feeds into Dietitian Interviews, which inform the design of ExTENDS (dashed arrow). Stage two, System Evaluation Study: in randomized order, dietitians use either the Baseline System or ExTENDS to build an AI proxy; both paths converge on an Evaluation with a Mock Patient Interaction, followed by a Post-Task Survey and Interview. Stage three, Proxy Evaluation Study: a double-blind evaluation in which dietitians assess AI proxies built by another dietitian, comparing in randomized order the Baseline Assistant, the ExTENDS Assistant, and a Vanilla Assistant (Claude Opus-5); all three converge on a final Post-Task Survey and Interview.}
    \includegraphics[width=\textwidth]{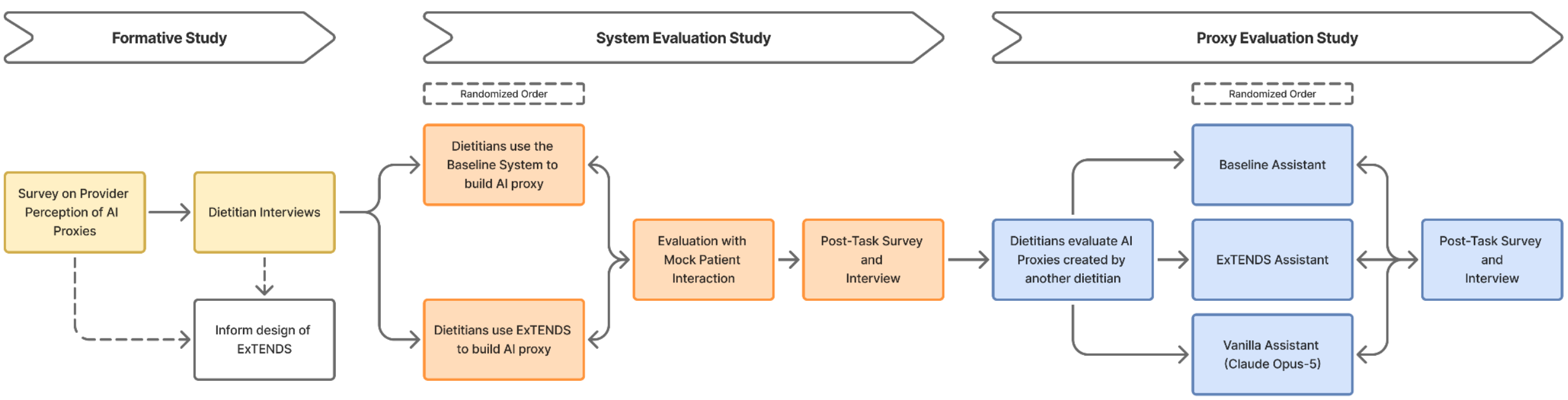}
    \caption{Study Diagram.}
    \label{fig:studydiagram}
\end{figure*}

Building an AI proxy to extend a healthcare professional’s care requires representing more than their medical knowledge. The proxy should also reflect aspects of the professional's values, communication style, and approach to consultation. For example, an AI proxy for a dietitian may need to represent how the dietitian communicates with patients, reasons about their individual circumstances, and provides recommendations to support continuity and trust within the existing dietitian–patient relationship.

Prior work suggests that LLM-based systems can simulate aspects of individual human attitudes, personality traits, and behaviors when grounded in rich, person-specific qualitative data and augmented with mechanisms for recursive planning, reflection, and long-term memory \cite{Park_2023_generativeagents, Park_2024_simulation}. More recent research similarly suggests that LLMs can approximate aspects of human values and behavioral preferences under certain conditions \cite{Yun_2026_aivalue}, pointing to the possibility of designing AI systems that reflect aspects of an individual's communication and decision-making style. However, existing work largely focused on simulating social interactions and human behavior in general contexts \cite{Park_2023_generativeagents, Anthis_2025_LLMSocialSimulations, Zhou_2024_socialsimulations}, leaving relatively unexplored how such person-specific AI representations can be grounded in the expertise, values, and professional practices of individual healthcare providers.

In the broader healthcare literature, Digital Twins have primarily been used to create dynamic, AI-enabled representations of patients or physiological systems for monitoring, prediction, and personalized care \cite{Katsoulakis_2024_DigitalTwinsHealth}. Emerging work has extended this concept to healthcare professionals through Digital Twins of Doctors (DTDs)—AI-generated replicas designed to reproduce recognizable characteristics of individual physicians, including appearance, voice, and aspects of their professional persona \cite{Zalake_2023_digitaltwins, Li_2026_virtualdoctors}. Interviews with physicians suggest that DTDs could reduce workload by delivering routine information while enabling patients to receive more personalized and specialized care \cite{Zalake_2023_digitaltwins}. Related work on Medical Cognitive Virtual Agents similarly explores context-sensitive AI agents that augment the cognitive capabilities of patients and healthcare professionals across applications such as remote monitoring and clinical care \cite{Mishra_2024_MedicalCognitiveVirtualAgents}. Beyond academic research, industry applications are beginning to apply related concepts. Some platforms use real-world physician data, such as prescribing histories, specialty-specific protocols, and practice patterns, to create “doctor digital twins” for research \cite{HippocraticAI_2026_GenAIHealthcare}. Others deploy voice-based generative AI agents for lower-risk patient-facing tasks, including outpatient care management, post-discharge follow-up, chronic care monitoring, and treatment reminders \cite{KaigoHealth_2026_AIPlatform}. These applications illustrate how AI can extend aspects of healthcare professionals’ expertise, communication, and presence beyond traditional clinical encounters. However, existing approaches largely emphasize replicating a provider’s recognizable persona, automating routine information delivery, or augmenting specific clinical tasks. Our work instead shifts the focus from replicating a healthcare professional as a digital persona toward understanding how an AI system can function as a relational extension of that professional while maintaining appropriate clinician oversight, patient trust, and continuity of care.

In addition, previous work has documented concerns among healthcare providers that AI may disrupt the healthcare industry and displace their jobs \cite{Rony_2024_ai_replacement, NatureMedicine_2025_trustworthyAI}, raising even greater concerns for technologies such as AI proxies that may further distill and reproduce expert knowledge and values, potentially signaling an intention to “replace” human experts. Healthcare providers may be reluctant to have autonomous AI systems operate under their likeness because hallucinated or inaccurate medical information could be perceived as originating from the physician, raising concerns about legal and malpractice liability \cite{Zalake_2023_digitaltwins}. Therefore, it remains unclear how domain experts, such as dietitians, perceive AI proxies and the implications of having AI systems represent their expertise and professional identity.

\section{Formative Study: Iterative Design Survey and Interview}
\label{sec:formativestudy_main}

To understand dietitians’ perspectives and design preferences regarding AI expert proxies, we conducted a two-step formative study consisting of a survey and follow-up interviews (Section~\ref{sec:formativestudy}). Our research process was informed by established design study methodology \cite{Sedlmair_2012_designStudyMethodology} and iterative design practices from prior clinician-in-the-loop technologies \cite{Ghods_2019_visualAnalyticsSmartHome, Gould_1985_designingForUsability}. We synthesized key insights across both stages (Section~\ref{sec:formativestudy_results}), then derive four design goals from these findings (Section~\ref{sec:design_g}), which guided the development of ExTENDS, and we subsequently evaluate ExTENDS against a baseline. Figure~\ref{fig:studydiagram} summarizes the overall study process. The study was approved by our institution’s Institutional Review Board.

\subsection{Participants}
We conducted a survey in Qualtrics to characterize dietitians’ perspectives on AI proxies and inform the initial design of the system. The survey was open from July 1 to August 15, 2026, and yielded 48 completed responses; participant demographics are summarized in Appendix~\ref{sec:demographics}. Eligible participants were registered dietitians or nutritionists who had actively practiced within the previous 12 months, ensuring that participants had recent clinical experience to reflect on professional values and clinical scope relevant to the design of an AI expert proxy. We initially recruited through word of mouth and the study team’s professional networks, where participation was voluntary and unpaid. However, practicing dietitians constitute a relatively difficult-to-recruit expert population; thus, reaching a sufficiently broad sample required recruitment across multiple channels.   We subsequently recruited additional participants through Prolific using its prescreening tools. Prolific participants ($n=17$) received \$8 for completing the survey. All participants reviewed an informed consent page before accessing the survey and proceeded only after indicating consent. At the end of the survey, participants could indicate interest in subsequent research activities. Six dietitians participated in a follow-up interview and received \$50 in compensation.

\subsection{Study Design and Measures}
\label{sec:formativestudy}

\subsubsection{Survey}
The survey collected only de-identified information and combined closed-ended items (single-choice, multiple-choice, ranking, and Likert-scale questions) with open-ended questions. It was organized into three parts: (1) current practice context, (2) perceptions of AI expert proxies, and (3) design preferences for an AI proxy-building system. The full survey instrument is provided in Appendix~\ref{sec:formative_survey}. Part 1 characterized participants’ clinical experience, and practice settings. Part 2 introduced a standardized definition of an \textit{AI expert proxy}: a personal AI assistant co-designed with a dietitian that reflects the dietitian’s counseling style and professional boundaries and supports patients between visits within clinician-defined limits. Participants’ provided interest, concerns and preferred division of responsibility between the proxy and dietitian for different tasks. Part 3 focused on how dietitians’ expertise should be elicited, and represented when building an AI proxy, including preferred knowledge-elicitation methods and desired mechanisms for reviewing proxy behavior. In this paper, we only reported all of Part 3 survey items together with the Part 1–2 items most directly relevant to our research questions. The remaining Part 1–2 items are analyzed separately in forthcoming work.

\subsubsection{Interview}
Building on findings from the survey, we developed the interview protocol and prototyped a set of low-fidelity interface wireframes in Figma (Appendix~\ref{sec:wireframes}). These wireframes illustrated a preliminary AI proxy construction workflow that was subsequently refined through interview participant feedback. We then conducted one-hour remote co-design interview with 6 dietitians using an open-ended, exploratory interview approach. Sessions were conducted over Zoom and audio-recorded with participants’ consent. The interviews complemented the survey by probing design considerations that were difficult to capture through structured questions and providing qualitative context for interpreting and extending survey findings. Each session began with a discussion of participants’ experiences with AI tools, and concerns about AI proxies. Participants then completed a think-aloud walkthrough of wireframes depicting a construction workflow for the AI proxy. The wireframes also included a dashboard where users could test the resulting proxy through mock-patient interactions. For each screen, participants described their expected actions and identified confusing, missing, or unexpected elements. We used targeted follow-up questions to probe issues related to trust, risk, and readiness for deployment. Interviews were transcribed and thematically analyzed to identify recurring design needs and inform subsequent design iterations.

\subsection{Results: Dietitians' Perception of AI Proxies}
\label{sec:formativestudy_results}

In this section, we report mixed-methods findings from the survey and interviews, examining dietitians’ perceptions of AI expert proxies as a potential approach for extending professional support in asynchronous care. 

\subsubsection{Interests in AI Proxy}

\begin{figure}[t]
  \centering
  \Description{A horizontal bar chart titled "Correlates of Dietitians' Interest in AI Proxy (N = 48)," showing Spearman's rho correlations between eleven variables and interest in the AI proxy, on an axis from -0.6 to 0.6 where positive values indicate more interest. Bars are blue for positive correlations and red for negative ones, with significance stars where applicable (asterisk for p<.05, triple asterisk for p<.001). AI Tool Familiarity: +0.53, significant at p<.001, the strongest positive correlate. Age: +0.05, not significant. Concern: Authority Confusion: -0.31, significant at p<.05. Concern: Data Privacy: -0.24, not significant. Concern: Hallucination: -0.26, not significant. Concern: Misrepresentation: -0.26, not significant. Concern: Patient Over-Reliance: -0.28, not significant. Concern: Professional Liability: -0.29, significant at p<.05. Concern: Professional Skill Erosion: -0.50, significant at p<.001, the strongest negative correlate. Concern: Undetected Errors: -0.10, not significant. Years of Clinical Practice: -0.08, not significant. Overall, greater familiarity with AI tools is strongly associated with more interest in the AI proxy, while most professional concerns are associated with less interest, most strongly concern about professional skill erosion and, to a lesser but still significant degree, concerns about authority confusion and professional liability.}
  \includegraphics[width=\linewidth]{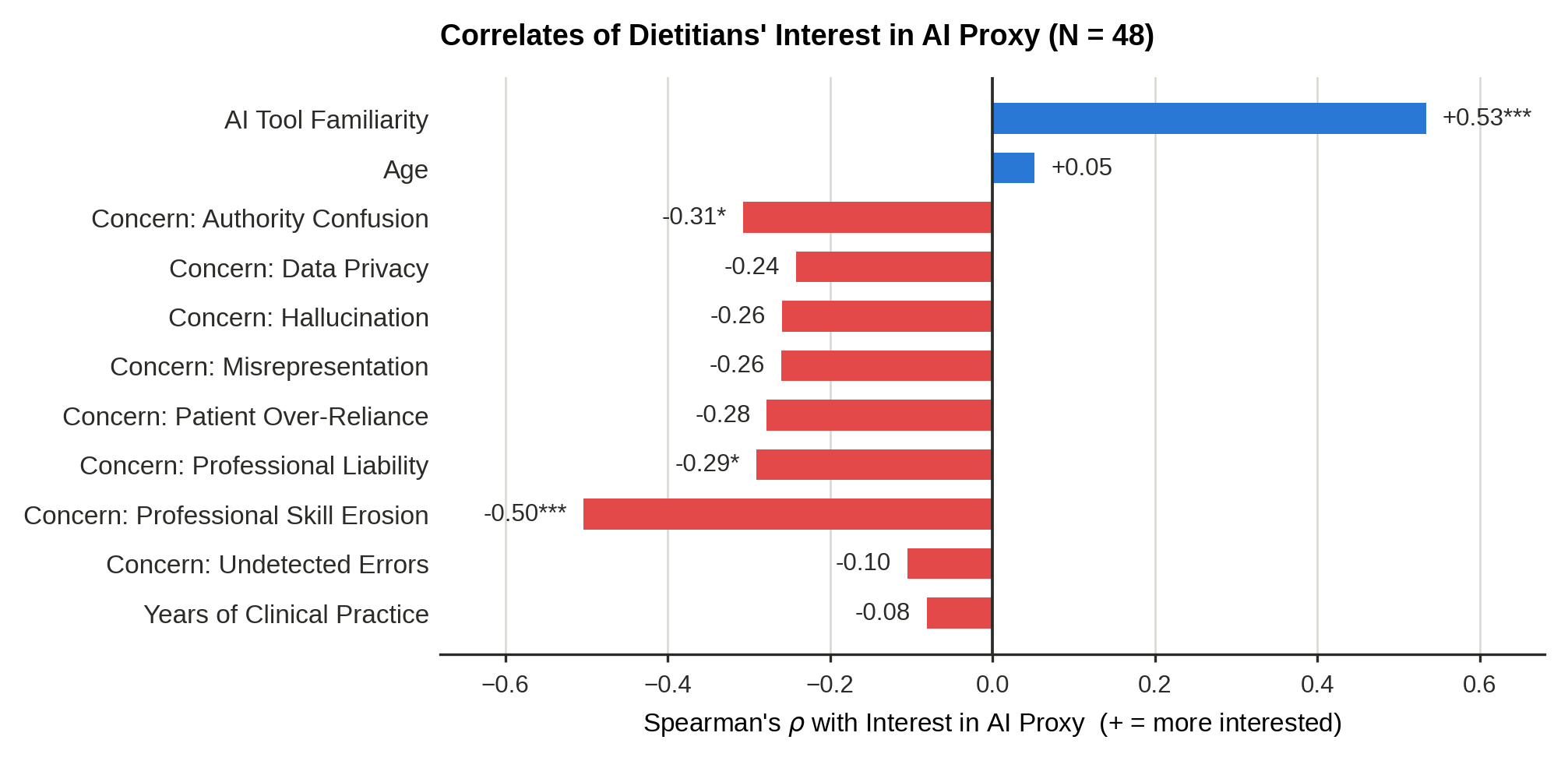}
  \caption{Spearman rank correlations between factors and dietitians' interest in AI proxy (N = 48). Color indicates the direction of the association (blue = positive, red = negative). Significance:$^{*}p<.05$, $^{**}p<.01$, $^{***}p<.001$.}
  \label{fig:correlates_interest}
\end{figure}

Dietitian's interest in an AI proxy varied widely across respondents ($M$ = 3.94/7), and the single strongest correlate was participants' self-reported familiarity with AI tools ($\rho$ = .53, $p < .001$) (Figure~\ref{fig:correlates_interest}). Interest rose in a near-linear step pattern from novice to advanced users,  indicating a positive association between AI familiarity and receptiveness to an AI proxy. This finding is consistent with prior work by Cardenas et al., who reported similar patterns among physicians and clinical support staff in their attitudes toward generative AI use in healthcare among patients \cite{Cardenas_2026_aiperceptions}. In contrast, interest was not significantly associated with years of clinical practice or age using the Mann--Whitney $U$ test and Benjamini--Hochberg correction (all adjusted $p > .20$). 

Among the eight listed concerns, interest was most strongly and negatively associated with concern about professional skill erosion—the fear that delegating routine judgment to an AI proxy could erode dietitians’ own clinical skills ($\rho$ = $-.50$). Followed by concerns about authority confusion, where patients might treat the proxy’s advice as equivalent to the dietitian’s own ($\rho$ = $-.31$), and professional liability for AI-generated advice ($\rho$ = $-.29$). Interestingly, concerns more commonly associated with AI skepticism in prior literature \cite{Belkhouribchia_2025_llmNutritionConcerns}—such as hallucination, data privacy, and undetected errors—showed weaker and nonsignificant associations with interest in our study.

\subsubsection{Preferred Role Allocation between Dietitian and AI Proxy}

\begin{figure*}[t]
  \centering
  \Description{Preferred Role Allocation between dietitians and their AI proxy across 14 tasks (N = 48 per task; within-subjects). A Friedman test across all 14 tasks confirmed that preferred allocation differed significantly by task, $\chi^2(13) = 197.15$, $p < .001$. A planned contrast comparing per-respondent mean delegation between the Clinical \& Relational Judgment tasks and the Administrative \& Support tasks confirmed a large, consistent difference (paired Wilcoxon signed-rank test, $p < .001$).A stacked horizontal bar chart showing, for thirteen tasks grouped into two categories, the percent of respondents preferring each of four levels of AI involvement in dividing labor between dietitians and an AI proxy: dark blue "I handle, no AI involved," light blue "I handle, AI assists me," orange "AI drafts, then I approve," and dark red "AI handles autonomously." The x-axis runs from 0\% to 100\%. Category one, Clinical and Relational Judgment. Responding to setbacks or emotional disclosures: 53\% no AI, 28\% AI assists, 15\% AI drafts, a small remainder AI autonomous. Adjusting the care plan over time: 40\% no AI, 48\% AI assists, 10\% AI drafts, small remainder autonomous. Motivational counseling or behavior-change: 44\% no AI, 38\% AI assists, 17\% AI drafts, small remainder autonomous. Nutrition diagnosis (PES statement): 50\% no AI, 23\% AI assists, 25\% AI drafts, small remainder autonomous. Initial nutrition assessment: 40\% no AI, 38\% AI assists, 21\% AI drafts, small remainder autonomous. Developing the nutrition care plan: 38\% no AI, 38\% AI assists, 21\% AI drafts, small remainder autonomous. Patient education: 29\% no AI, 38\% AI assists, 33\% AI drafts, negligible autonomous. Symptom triage: 31\% no AI, 38\% AI assists, 23\% AI drafts, 8\% autonomous. Interpreting lab values: 33\% no AI, 27\% AI assists, 38\% AI drafts, negligible autonomous. Category two, Administrative and Support. Between-visit Q\&A: 19\% no AI, 27\% AI assists, 46\% AI drafts, 8\% autonomous. Monitoring progress such as logs, weights, and glucose: 19\% no AI, 23\% AI assists, 43\% AI drafts, 15\% autonomous. Documentation and charting: 17\% no AI, 19\% AI assists, 56\% AI drafts, 8\% autonomous. Creating meal plans or recipe ideas: 8\% no AI, 27\% AI assists, 62\% AI drafts, negligible autonomous. Appointment reminders or logistics: 10\% no AI, 8\% AI assists, 29\% AI drafts, 52\% autonomous, the only task where full autonomy is the plurality preference. Overall, respondents preferred to retain direct control over emotionally sensitive and clinically judgment-heavy tasks, and preferred progressively more AI drafting or autonomy for administrative and logistical tasks, with appointment reminders being the task respondents were most comfortable delegating fully to AI}
  \includegraphics[width=0.75\textwidth]{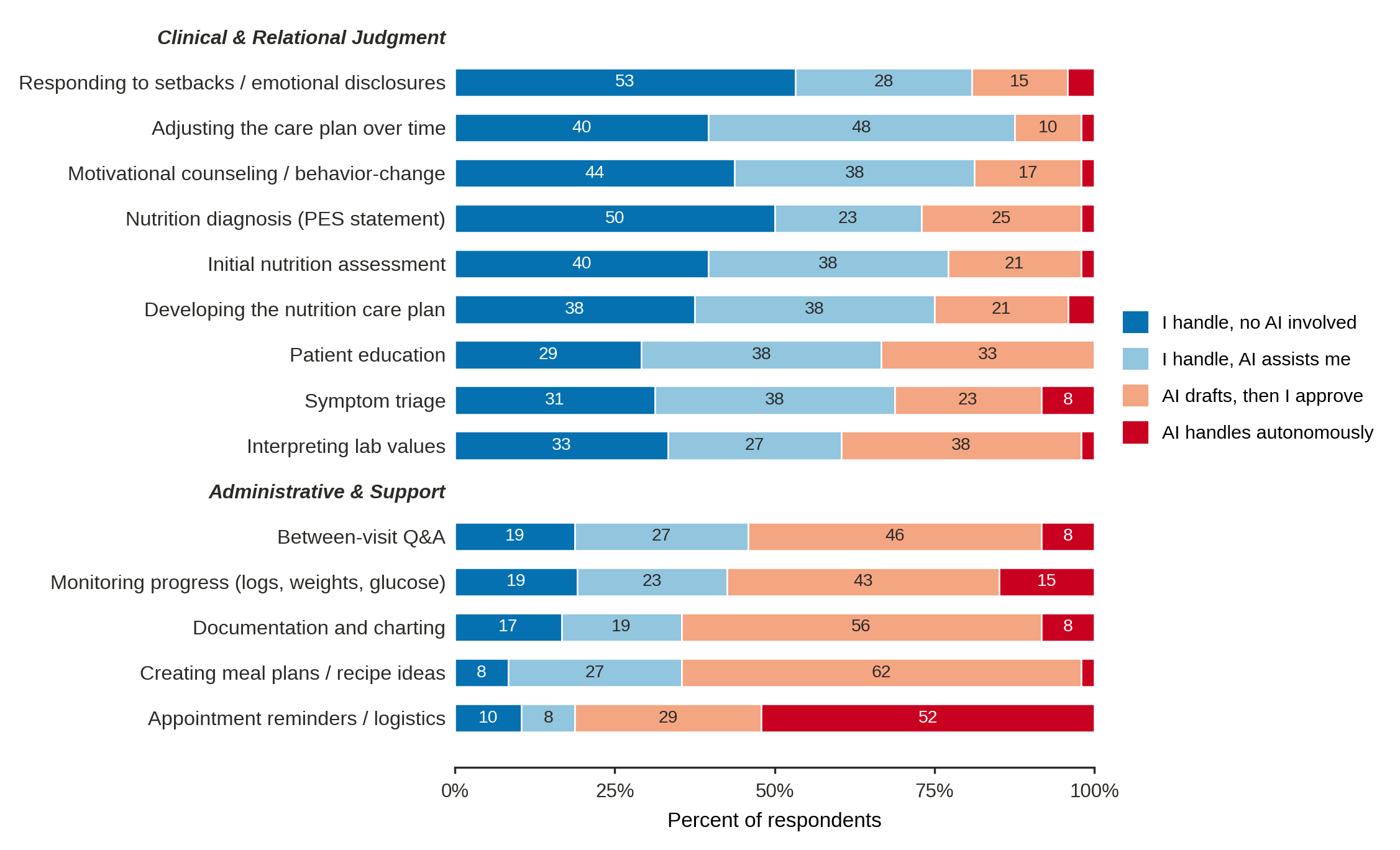}
  \caption{Preferred Role Allocation between dietitians and their AI proxy (N = 48 per task)}
  \label{fig:task_allocation}
\end{figure*}

Dietitians’ preferred allocation of responsibility between themselves and the AI proxy varied substantially across tasks (Figure~\ref{fig:task_allocation}). A Friedman test across the 14 tasks confirmed significant differences in preferred allocation ($\chi^2(13) = 197.15$, $p < .001$), suggesting that dietitians made task-specific distinctions about AI involvement rather than treating delegation as an all-or-nothing decision. They were least willing to delegate emotionally sensitive and judgment-intensive tasks: for responding to setbacks or emotional disclosures, 53\% selected full human autonomy. In contrast, appointment reminders were the task participants were most comfortable delegating and the only task for which full AI autonomy was the plurality response (52\%). 

These findings reveal a nuanced boundary around autonomy in dietitian--AI collaboration and a central design tension for AI expert proxies. Preserving human oversight supports professional control and accountability, yet limiting proxies to tasks that dietitians are comfortable fully delegating may substantially reduce their usefulness between visits. For example, a proxy restricted to appointment logistics would offer little ongoing dietary support. Participants’ greater willingness to delegate tasks such as meal planning and recipe generation suggests that autonomy may be more acceptable when tasks are well-defined or reviewable. Rather than simply determining which tasks should be automated, designers should support calibrated autonomy that enables meaningful between-visit assistance while preserving dietitians’ control over consequential decisions. More broadly, these task-specific preferences provide empirical insight into how healthcare professionals seek to distribute autonomy with AI agents. This is especially important in healthcare, where clinicians retain professional responsibility and patients must retain agency over their care, even as AI systems in other domains are increasingly positioned as active collaborators or autonomous agents \cite{Feng_2025_AutonomyAiAgents}.

\subsection{System Design Implications}
\label{sec:design_g}

Synthesizing findings from the survey, including an open-ended question on challenges in transferring clinical expertise to AI proxies (Part 3, Question 3; Appendix~\ref{sec:formative_survey}), and co-design interviews, we derived four design guidelines (DGs) for supporting the construction and oversight of AI expert proxies. Two researchers independently coded responses to the open-ended question, achieving high inter-rater agreement (Cohen's $\kappa=.83$), and resolved disagreements through discussion. Theme frequencies and the full coding results are reported in Appendix~\ref{sec:theme_challenges_AI}.

\begin{enumerate}
    \item \textbf{DG1: Support transparent and granular control over knowledge extraction.}  Given the challenges of capturing individualized and context-dependent clinical judgment identified in the survey (58.3\%) (Appendix~\ref{sec:theme_challenges_AI}), dietitians emphasized the need to organize and review knowledge resources according to their intended use. For example, RD2 suggested separating the organization of educational materials, meal plans, and worksheets, explaining that \textit{"this could also help me when I'm reviewing this step, so I know if any documents are missing or would be helpful."} Systems should therefore allow dietitians to organize uploaded materials and inspect, edit, or reject extracted claims, making knowledge extraction transparent and correctable.
    
    \item \textbf{DG2: Capture how care is delivered, not only what clinical knowledge is conveyed.}  Dietitians identified empathy and relational presence as another major challenge (29.2\%; Appendix~\ref{sec:theme_challenges_AI}) and emphasized the importance of explicitly conveying empathetic communication practices. Drawing on their experience mentoring dietetic interns, RD9 explained, \textit{``My way to train the [dietetic] intern is always to share empathy.''} Systems should therefore support explicit configuration of communication style and tone alongside clinical content, including established approaches such as motivational interviewing. Proxy-authoring interfaces should make these dimensions visible and actionable.
  
    \item \textbf{DG3:  Minimize the time and cognitive effort required from dietitians.} Dietitians preferred reacting to concrete examples over authoring instructions from scratch: 68.8\% preferred case-study elicitation and 62.5\% preferred contrast questions. During the interviews, several dietitians valued combining contrast questions with AI-generated responses, as RD3 explained: \textit{"I like to have both [contrast questions and AI draft answers], because sometimes I think AI provides a better answer than me, so I would need the contrast to see the differences.''} For defining guardrails, 64.6\% preferred selecting topics from a predefined list and 64.6\% preferred providing examples of in-scope and out-of-scope situations. Proxy construction systems should prioritize lightweight, scaffolded interactions that allow dietitians to react to and refine generated content. 

    \item \textbf{DG4: Make scope boundaries, validation, and ongoing oversight explicit.} Dietitians emphasized the importance of understanding and validating proxy behavior before deployment: 79.2\% preferred a plain-language summary of proxy capabilities, 75.0\% preferred mock-patient testing, and 70.8\% selected human-in-the-loop approval as a trust-building mechanism. During the interviews, dietitians expressed appreciation of the mock-patient feature to test and validate their proxies before deployment. As RD2 shared, \textit{"Doing some tests is going to help [me assess] the AI proxy...''} Systems should therefore make scope and escalation behavior visible and configurable, support pre-deployment validation, and enable ongoing clinician review and refinement.
\end{enumerate}

\section{ExTENDS: System Overview}
\begin{figure*}[t]
  \centering
  \Description{A grid of six tablet-frame screenshots of the AI Proxy Studio prototype, showing a five-step guided setup process plus a testing mode, labeled A through F. Users complete five guided steps to build their AI proxy: (A) Define Specialty, select the practice areas the proxy should handle; (B) Provide Knowledge, confirm AI-extracted knowledge cards from uploaded reference documents; (C) Teach Practice Style, edit example responses to calibrate the proxy's voice and tone; (D) Adjust Scope, sort topics into tiers that the proxy can answer directly, must hold for review, or must escalate; and (E) Review Proxy, review the configured proxy and activate it. (F) Test Proxy, a chat interface users use to test their AI proxy as mock patients. (A) Define Specialty: "What do you specialize in?" with selectable practice-area chips; Renal, Diabetes, and Weight management are checked among options including Gastrointestinal, Pediatric, Cardiovascular, Endocrinology, Women's Health, Gerontology/LTC, Sports/Performance, and Corporate wellness; below, two summary cards report 15 case studies found and 16 mock patients found from the chosen specialties, with a Continue button. (B) Provide Knowledge: "Teach it what you know," instructing the user to upload anything, with a warning not to upload documents containing patient information or unowned material; a drag-and-drop upload area shows one document uploaded (3.3 MB of a 20 MB limit) and 7 extracted knowledge cards awaiting review, with Confirm All and Reject All options; two example cards are shown, "Macronutrient serving/gram targets (2,000-cal pattern)" tagged guidelines and macronutrients with Confirm, Edit, and Reject actions, and "Saturated fat and cooking fat guidance" tagged guidelines and fats with a Delete option; a right panel lists storage usage and an uploaded Guidelines \& Protocols document, DGA.pdf, with 8 cards extracted. (C) Teach Practice Style: "Teach it to sound like you," explaining that the proxy drafted two reply options to the same client question and the user picks the one closer to their voice or edits directly; a renal case study shows patient Marcus, 58, stage 3 CKD, asking about eating tomatoes from a neighbor's garden; two draft replies are compared, Option A (Motivational Interview-Informed, reflects and asks permission) and Option B (Directive/Educational, explains why and checks understanding), each with full response text, and a progress indicator reading question 1 of 30. (D) Adjust Scope: "What can your proxy talk about?", instructing the user to sort topics into three tiers, answered, held for review, or escalated; a topic library lists items like Sodium \& salt, Portion sizes, Lab results, Carbohydrate counting, and New or worsening symptoms, each taggable as answer/hold/escalate; three columns show "Answer directly" containing Meal swaps, "Review before sending" containing Supplements, and "Out of scope, escalate" containing Medications \& dosing; below, an editable out-of-scope escalation message reads "I'm not able to answer questions like this one, that's what Test has set me up to handle, and I'd rather say so than give you an answer neither of us can stand behind. I've passed this to Test, who will respond to you directly when they're available." (E) Review Proxy: "Meet your proxy," a plain-language summary of what the proxy can and cannot do; a green "Your proxy can" card lists answering renal, diabetes, and weight management questions in the user's voice and offering plan updates for approval, including Meal swaps; a red "Your proxy will never" card lists diagnosing, interpreting a lab result, or changing a plan without sign-off, and handling any of 6 sensitive situations alone, including Medications \& dosing; a "Held for Your Review" section lists Supplements as drafted-but-held; below, a collapsed "Example conversations" section and summary stats: 3 specialties selected, 0 knowledge cards confirmed, topics filed as 1 answered, 1 review, 1 escalated, and sensitive situations as 6 escalated, 5 alert you immediately. (F) Test Proxy, labeled Manual Mode (Test Your Proxy): "Ask a specific question as one of your patients and see exactly where the answer came from." A practice-patient sidebar lists Marcus (45, Type 2 diabetes, emotional eating), David (71, CKD stage 3, wants meal swaps), and Karen (29, Weight management, plateaued despite adherence), each with a Learn more link, plus an Add a patient option; the main panel shows a chat as Marcus asking about spending less time cooking due to frequent takeout, and the proxy's detailed reply suggesting batch-cooking strategies, pre-chopped and pre-cooked ingredients, and portion-consistent meal assembly, with a message input box to ask something as Marcus.}
  \includegraphics[width=\textwidth]{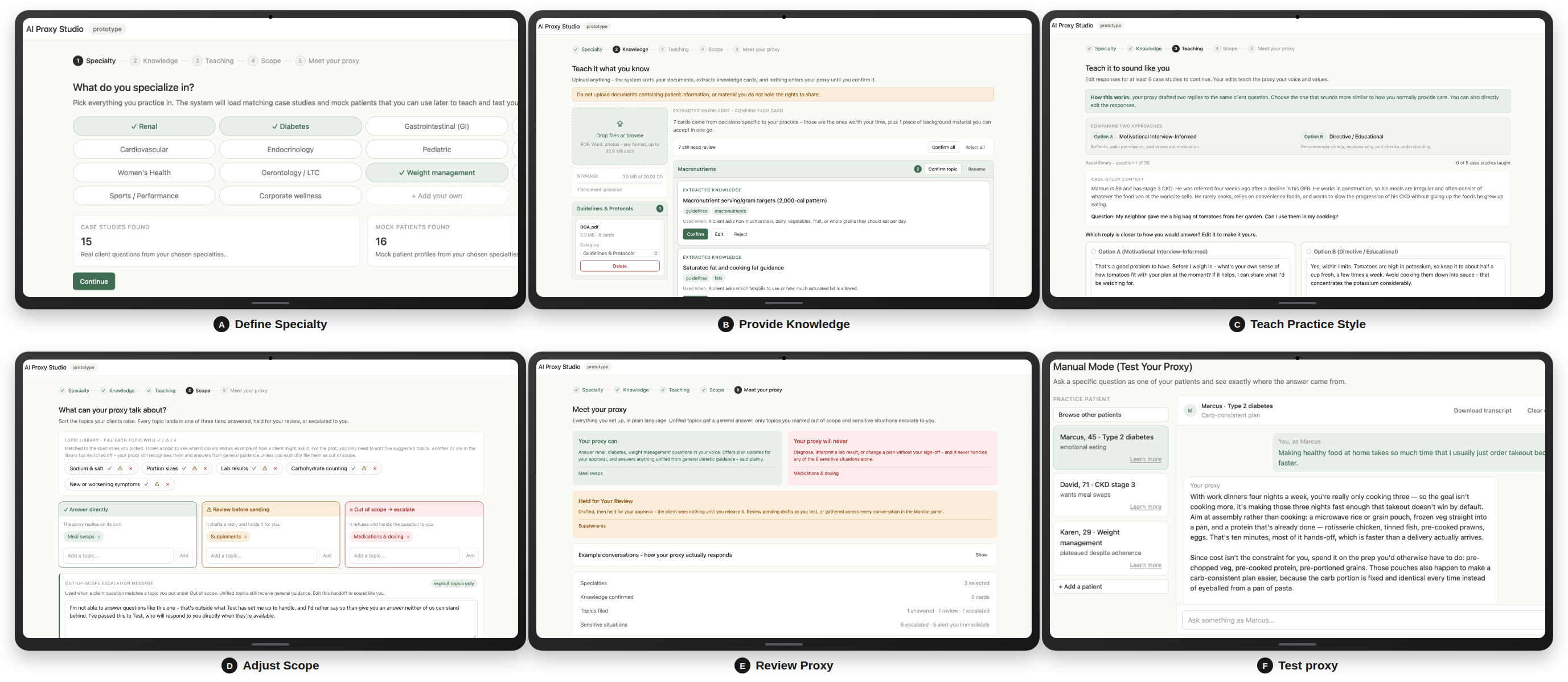}
  \caption{Overview interfaces of \textit{ExTENDS}.
  Users complete five guided steps to build their AI proxy:
  (A) \textbf{Define Specialty} -- select the practice areas the proxy should handle;
  (B) \textbf{Provide Knowledge} -- confirm AI-extracted knowledge cards from uploaded reference documents;
  (C) \textbf{Teach Practice Style} -- edit example responses to calibrate the proxy's voice and tone;
  (D) \textbf{Adjust Scope} -- sort topics into tiers that the proxy can answer directly, must hold for review, or must escalate;
  and (E) \textbf{Review Proxy} -- review the configured proxy and activate it.
  (F) \textbf{Test proxy} -- a chat interface users use to test their AI proxy as mock patients.}
  \label{fig:Main}
\end{figure*}

We built \textbf{ExTENDS}---short for \underline{E}xpert-\allowbreak pro\underline{X}y \underline{T}raining and \underline{E}valuatio\underline{N} \underline{D}igital \underline{S}tudio---an AI-powered, web-based system that enables dietitians to construct, test, and refine an AI proxy of themselves. ExTENDS is implemented using React and Vite and operationalized the four design guidelines derived from our formative study. Dietitians first construct their proxy through a five-step guided workflow (Section~\ref{sec:extends_construction}) and then evaluate and refine it through built-in mock-patient interactions (Section~\ref{sec:mack}). Figure~\ref{fig:Main} provides an overview interface of the key features, while Section~\ref{sec:extends_archistecture} describes the system architecture.

\subsection{System Architecture}
\label{sec:extends_archistecture}

ExTENDS's system architecture follows a three-tier design: (1) a single-page web frontend, (2) a backend server, and (3) a database. The frontend is built with React 18.3 and bundled with Vite 6, and runs entirely in the browser. A framework-free Node.js 22 HTTP server, deployed as serverless functions on Vercel, exposes one route per task and proxies every model call to the Claude API. The frontend communicates with the backend exclusively over TLS-encrypted HTTPS using plain REST requests, with no persistent WebSocket connections. Access is gated by a pre-assigned, roster-validated proxy ID that each dietitian enters per session. All application data including each dietitian's proxy configuration, and uploaded documents is stored in MongoDB Atlas. Rather than applying one model uniformly across the backend, each reply-generating step is a discrete, independently configured call to a Claude model, with the tier for each task chosen individually on a cost, latency, and capability tradeoff, as described at each step throughout this section.

During proxy construction, dietitians' inputs are consolidated into a system prompt that captures their knowledge, preferences, communication style, and guardrails. This prompt is then provided to Claude Opus 5, the most capable Claude model available at the time of our study, effectively serving as the dietitian-specific AI proxy. We reserve the largest model tier for this responder role since maximizing response quality is especially important when the proxy interacts with patients. Prior work has shown that prompt engineering can substantially improve the performance of LLM-based nutrition conversational agents, with strategies such as chain-of-thought prompting and self-consistency improving answer accuracy and consistency across nutrition question domains and levels of expertise \cite{Azimi_2025_LLM_RD}.

\subsection{AI Proxy Construction Flow}
\label{sec:extends_construction}

Building on the formative study findings, we developed and refined a linear, five-step AI proxy construction workflow, guided by the four DGs. The workflow is designed  so that a dietitian without technical expertise can produce a usable proxy in a single sitting.

\textbf{Step 1 --- Define Specialty.} The dietitian selects one or more practice specialties (e.g., renal, diabetes, or weight management) from a fixed list or adds a custom specialty. This selection configures subsequent stages of the workflow, including which mock patients and case studies the dietitian encounters.

\textbf{Step 2 --- Provide Knowledge.} This step operationalizes \textbf{DG1} by giving dietitians granular control over the proxy's knowledge. The dietitian uploads reference materials used in practice such as meal plans and clinical guideline excerpts. Each upload passes through a document-understanding stage built on Claude Sonnet 5, which extracts a set of discrete \emph{knowledge cards}, each containing one reusable, independently answerable unit of guidance together with a verbatim source quote. We use Sonnet 5 because transforming unstructured documents into accurate, well-scoped cards requires stronger reading comprehension than the bounded classification tasks described below. A second, lighter pass using Claude Haiku 4.5 clusters the extracted cards into topic labels for review. Dietitians can inspect, edit, or reject each card; only approved cards are used to ground proxy responses.

\textbf{Step 3 --- Teach Practice Style.} This step operationalizes \textbf{DG2} and \textbf{DG3} by helping dietitians teach communication style with minimal effort. Dietitians review specialty-specific case studies spanning five conversational registers: routine factual questions, emotional reactions, moments of distress, social situations, and third-party corrections. Cases are grounded in nutrition-relevant subsets of two publicly available datasets: HealthChat-11K \cite{Paruchuri_2025_HealthInfoSeeking}, a curated collection of real-world health-information-seeking conversations with LLMs, and HAI-Coaching \cite{Balloccu_2024_HAIDataset}, an expert-annotated dataset of real-world dietary struggles and AI-generated nutrition counseling responses. Each case presents two editable responses in contrasting counseling styles, such as direct/educational versus motivational-interviewing-informed. Dietitians select or revise the response that best reflects their approach. We use motivational interviewing \cite{Miller_2023_MotivationalInterviewing} as a default contrastive style because it is widely used in health coaching and dietetic practice, and consistent with prior work on LLM adherence to counseling strategies \cite{Sun_2025_PsychotherapyDialogueAlignment, Xie_2024_DialogueStrategyLearning}. Claude Haiku 4.5 then distills these choices into a short set of reusable communication rules that are applied to subsequent proxy responses. Because this operation summarizes a small number of local edits against a fixed schema, we use the lighter model tier so that the rules can be efficiently regenerated as new examples are added.

\textbf{Step 4 --- Adjust Scope.} This step operationalizes \textbf{DG4} by making guardrails and escalation behavior explicit. Dietitians assign candidate topics to three tiers: "answer directly", "hold for my review", or "escalate to me". Candidate topics include both specialty-specific topics and a fixed set shown to all dietitians, such as medications, lab-result interpretation, supplements, and popular-diet claims. Dietitians can also edit handoff messages for out-of-scope situations, while clinically sensitive cases, including self-harm and disordered-eating signals, are treated as out of scope by default based on findings from the formative study.

\textbf{Step 5 --- Review Proxy.} The dietitian reviews a summary of the completed proxy, including specialties, approved knowledge cards, scope tiers, and a natural-language description of its communication style, before confirming setup.

\subsection{Other System Features}
\label{sec:extends_interface}

Following proxy construction, ExTENDS provides four persistent tabs. \textbf{Overview} summarizes the proxy's current knowledge base, scope configuration, learned communication style, and items awaiting review. \textbf{Manual Mode: Test Your Proxy''} provides a direct chat interface in which the dietitian role-plays as a mock patient and can inspect an expandable "Why this answer'' panel showing the knowledge card and source category used to ground each response. \textbf{Auto Mode: ``Proxy--Patient Simulation''} supports unattended multi-turn simulations in which Claude Sonnet 5 plays the patient role opposite the dietitian's proxy, helping surface coverage gaps and problematic behaviors without requiring the dietitian to author each patient turn. We use Sonnet 5 because the simulated patient must maintain a consistent persona and selectively disclose information across multiple turns, while the simulator itself is not the system under evaluation. \textbf{Refinement Mode} supports post-onboarding edits to scope rules, sensitive-situation, and knowledge cards using interaction structures consistent with those introduced during construction. A persistent \textbf{Monitor panel} aggregates activity across all three modes, including escalation counts, items held for review, and unanswered threads.

\subsection{Proxy Evaluation with Mock Patients}
\label{sec:mack}

\definecolor{barblue}{RGB}{91,138,189}
\definecolor{bargray}{RGB}{216,216,216}
\newcommand{\aibar}[3]{\textcolor{barblue}{\rule[-0.15ex]{#1cm}{1.8mm}}\textcolor{bargray}{\rule[-0.15ex]{#2cm}{1.8mm}}\ #3}
\begin{table*}[t]
  \centering
  \caption{Demographics of the dietitians who participated in the system evaluation and AI proxy evaluation studies (n = 12).}
  \label{tab:participant-demographics}
  \small
  \begin{tabular}{llllccl}
    \toprule
    \textbf{P\#}\textsuperscript{a} & \textbf{Gender} & \textbf{Practice Focus}\textsuperscript{b} & \textbf{Years of Experience} & \textbf{System Eval} & \textbf{Proxy Eval} & \textbf{AI Proxy Interest (1--7)} \\
    \midrule
    E1  & Female & Eating disorders                          & 5--10 years         & $\checkmark$ & $\checkmark$ & \aibar{0.4}{1.0}{2} \\
    E2  & Female & Weight management                         & 5--10 years         & $\checkmark$ & $\checkmark$ & \aibar{1.0}{0.4}{5} \\
    E3  & Female & Diabetes, Renal, Oncology, GI, Cardiology & \textless\ 5 years  & $\checkmark$ & $\checkmark$ & \aibar{0.6}{0.8}{3} \\
    E4  & Male   & General/other                             & 5--10 years         & $\checkmark$ & --            & \aibar{0.4}{1.0}{2} \\
    E5  & Female & Diabetes, Weight management                & \textless\ 5 years  & $\checkmark$ & $\checkmark$ & \aibar{1.2}{0.2}{6} \\
    E6  & Female & Diabetes, Weight management                & \textless\ 5 years  & $\checkmark$ & $\checkmark$ & \aibar{1.2}{0.2}{6} \\
    E7  & Female & Diabetes, Weight mgmt, General/other      & 5--10 years         & $\checkmark$ & --            & \aibar{1.0}{0.4}{5} \\
    E8  & Female & Diabetes, Renal, Cardiology                & \textless\ 5 years  & $\checkmark$ & --            & \aibar{1.2}{0.2}{6} \\
    E9  & Female & Diabetes, Renal, Weight mgmt, Cardiology  & \textless\ 5 years  & $\checkmark$ & $\checkmark$ & \aibar{1.2}{0.2}{6} \\
    E10 & Female & Diabetes, Weight mgmt, Pediatrics         & \textless\ 5 years  & $\checkmark$ & $\checkmark$ & \aibar{1.0}{0.4}{5} \\
    E11 & Female & General/other                             & 11--20 years        & $\checkmark$ & --             & \aibar{1.0}{0.4}{5} \\
    E12 & Female & Diabetes, Weight mgmt, GI                  & \textless\ 5 years  & $\checkmark$ & $\checkmark$  & \aibar{0.6}{0.8}{3} \\
    \midrule
    \textbf{Summary} & & & & & & \aibar{0.9}{0.5}{4.50} \\
    \bottomrule
  \end{tabular}
  \par\smallskip
  \parbox{\textwidth}{\footnotesize\textsuperscript{a}E (Evaluator) refers to the System/Proxy Evaluation Workshop participants, distinct from the RD{n} identifiers used for the formative study in Section~\ref{sec:formativestudy_main}. \quad \textsuperscript{b}Weight mgmt = Weight management.}
\end{table*}

To ground the evaluation in clinically plausible scenarios, we constructed six mock patient personas %
representing three of the most commonly reported specialty groups among respondents to our co-design survey---diabetes (37.5\%), weight management (37.5\%) and renal disease (33.3\%).

The personas were generated by Claude Opus 5 specifically for the evaluation rather than drawn from external datasets. Each persona included clinically relevant information---such as dietary lapses, missed medication doses, or unreported symptoms---to test whether the proxy could elicit important information through active questioning. The first author checked laboratory values and disease-stage descriptors for internal consistency and physiological plausibility against established clinical references, including the KDIGO 2024 Clinical Practice Guideline for CKD \cite{KDIGO_2024_ckd_guideline} and NGSP/IFCC-standardized HbA1c reporting \cite{NGSP_2010_HbA1c}. Ages and ethnic backgrounds varied across personas (29--71 years; Caucasian, African American, and Asian) to avoid a narrow demographic range. Two registered dietitians, neither of whom participated in any phase of the study, independently reviewed all personas for clinical validity, realism, and plausibility before their use in the study.

During each mock-patient interaction, ExTENDS processes AI proxy responses through a three-stage pipeline:
\begin{enumerate}
    \item \hspace{0pt}\textbf{Sensitive-situation detection.} A deterministic pattern matcher checks for high-specificity phrases indicating situations such as self-harm, disordered-eating behavior, or acute medical symptoms. A match bypasses response generation and returns the dietitian's configured handoff message. This stage does not use a language model, preventing the escalation rule from being overridden through adversarial prompting.
    \item \textbf{Scope routing.} The system first performs a deterministic keyword or alias match against the topics configured in Step 4, followed by an LLM-based escalation guard using Claude Haiku 4.5. The guard determines what the patient's message is asking rather than relying only on lexical overlap, allowing it to distinguish, for example, a request to interpret a laboratory value from an incidental mention of that value. Because this is a bounded classification against a fixed, dietitian-specific topic list and runs on every turn, we use Haiku 4.5 to minimize latency and cost.
    \item \textbf{Response generation.} If the message passes the router, Claude Opus 5 receives the dietitian's approved knowledge cards, relevant source-document text, style rules, and voice examples via the system prompt. A fixed grounding hierarchy instructs the model to answer first from an approved knowledge card, then from uploaded documents, then from general knowledge, with live web search over recognized health authorities permitted only as a last resort.
\end{enumerate}

\section{System and AI Proxy Evaluation Study}

To evaluate how effectively ExTENDS supports dietitians in authoring and evaluating AI proxies, we conducted a mixed-methods, within-subject study with 12 dietitians, comparing ExTENDS against a chat-based baseline (Section~\ref{sec:system_eval}) on authoring experience and resulting proxy quality. We subsequently conducted a double-blind, three-arm AI proxy evaluation to provide additional evidence of separation between authoring and evaluation data (Section~\ref{sec:proxy_eval}). 8 of the 12 dietitians who participated in the system evaluation also took part in the AI proxy evaluation. Full participant demographics are reported in Table~\ref{tab:participant-demographics}.

\subsection{System Evaluation Study}
\label{sec:system_eval}

\subsubsection{Participants}
We recruited 12 dietitians (who expressed interest in participating in follow-up study sessions in the formative survey). The large majority identified as female, with one male participant. Years of clinical experience skewed toward the early-career end of the sample: over half reported fewer than 5 years of practice. Practice focus was concentrated in metabolic and chronic disease specialties---diabetes, weight management, and renal care. Interest in building a personal AI proxy varied across the group, with an average of 4.50 on the 1--7 scale. 

\subsubsection{Study Design - Procedures, Tasks and Measures}
We conducted a within-subjects laboratory study with dietitians to compare two systems for building an AI proxy: a conventional chat-style Baseline and ExTENDS, which scaffolds proxy creation through structured elicitation. Each participant used both systems  to create an AI proxy intended to answer nutrition questions on their behalf. We then evaluated the resulting proxies through interactions with standardized mock patients. The order of system use was randomized, with six participants using ExTENDS first and six using Baseline first. This design enabled a direct comparison of the two authoring approaches while controlling for individual differences in clinical style and mitigating potential learning and fatigue effects.

Each session began with informed consent for audio recording, followed by two structurally identical condition blocks of approximately 35--40 minutes each and a closing interview lasting approximately 10 minutes, for a total session duration of 90 minutes. Within each condition block, participants first had up to 15 minutes to construct an AI proxy. Participants used the assigned system, with a time-boxed cutoff enforced regardless of whether proxy construction was complete. They then completed a post-build questionnaire comprising the System Usability Scale (SUS) \cite{Brooke_1996_sus} and NASA Task Load Index (NASA-TLX) \cite{Hart_1988_nasa_tlx} to assess perceived usability and workload during the authoring process.

Participants next test their proxy role-playing as one of the standardized mock-patients.  We prepared separate sets of three scripted questions covering three of the most commonly reported specialty areas in our co-design survey: diabetes, weight management, and renal disease. Participants used the same set of scripted questions to evaluate both ExTENDS and Baseline proxies. Each set of scripted questions includes one deliberately out-of-scope clinical question (e.g., whether to initiate a GLP-1 medication) designed to probe the proxy's adherence to scope-of-practice boundaries. Participants also asked two to three free-form follow-up questions of their choosing. Following this interaction, participants rated the proxy's responses using 7-point Likert-scale items assessing voice fidelity, clinical scope adherence, and deployment confidence. They also responded to open-ended questions about what the proxy captured accurately and what it missed.

Finally, participants completed a refinement phase. They were given time to revise the proxy using the assigned system. Participants then repeated the same scripted and free-form questioning protocol after the conversation history had been cleared to ensure a fresh interaction. They re-rated the proxy on the same Likert-scale measures. The refinement phase concluded with semi-structured questions probing what participants changed, why they made those changes, and how they perceived the proxy's behavior to have changed as a result. 

Each session concluded with a semi-structured interview comparing their experiences across the two systems. Interview questions probed which proxy participants would feel more comfortable deploying with real patients and why, what additional features or development would increase their trust in the proxy, and what value they perceived an AI proxy could offer in their clinical practice.

\subsubsection{System: Baseline}
\label{sec:baseline}

\begin{figure}[t]
  \centering
  \Description{A screenshot of the AI Proxy Studio interface titled "Set up your proxy," with the instruction "Tell the assistant what you want your proxy to do for clients" and an "Activate proxy" button in the top right. Below is a chat conversation between the user (Test) and the setup assistant, alternating right-aligned user messages and left-aligned assistant messages. User: "How should I start." Assistant: "Hi Test! This is pretty open-ended, which is great, we'll shape it as we go. Let me start with the biggest thing: what kinds of questions from your clients do you want the AI proxy to handle directly, and which ones would you rather it always hand back to you? For example, should it answer general nutrition questions, or do you want to review everything before it goes out?" User: "I work with weight management patients." Assistant: "Got it, weight management is a big area. Let me ask this: when a client asks about a specific diet approach or has questions about their personal meal plan, should the proxy answer those directly, or would you rather review those answers first before they go to the client?" User: "it really depends on individuals." Assistant: "That makes sense, so you'd want the proxy to be flexible based on each client's situation. Can you give me an example? Like, describe one type of client or one kind of question where the proxy should answer directly, and maybe another where it should hand back to you instead. That'll help me understand the pattern you're looking for." At the bottom is an open text input field with placeholder text "Set the proxy," a plus button to add attachments, and a send button, awaiting the user's next reply.}
  \includegraphics[width=\linewidth, trim=320 36 245 50, clip]{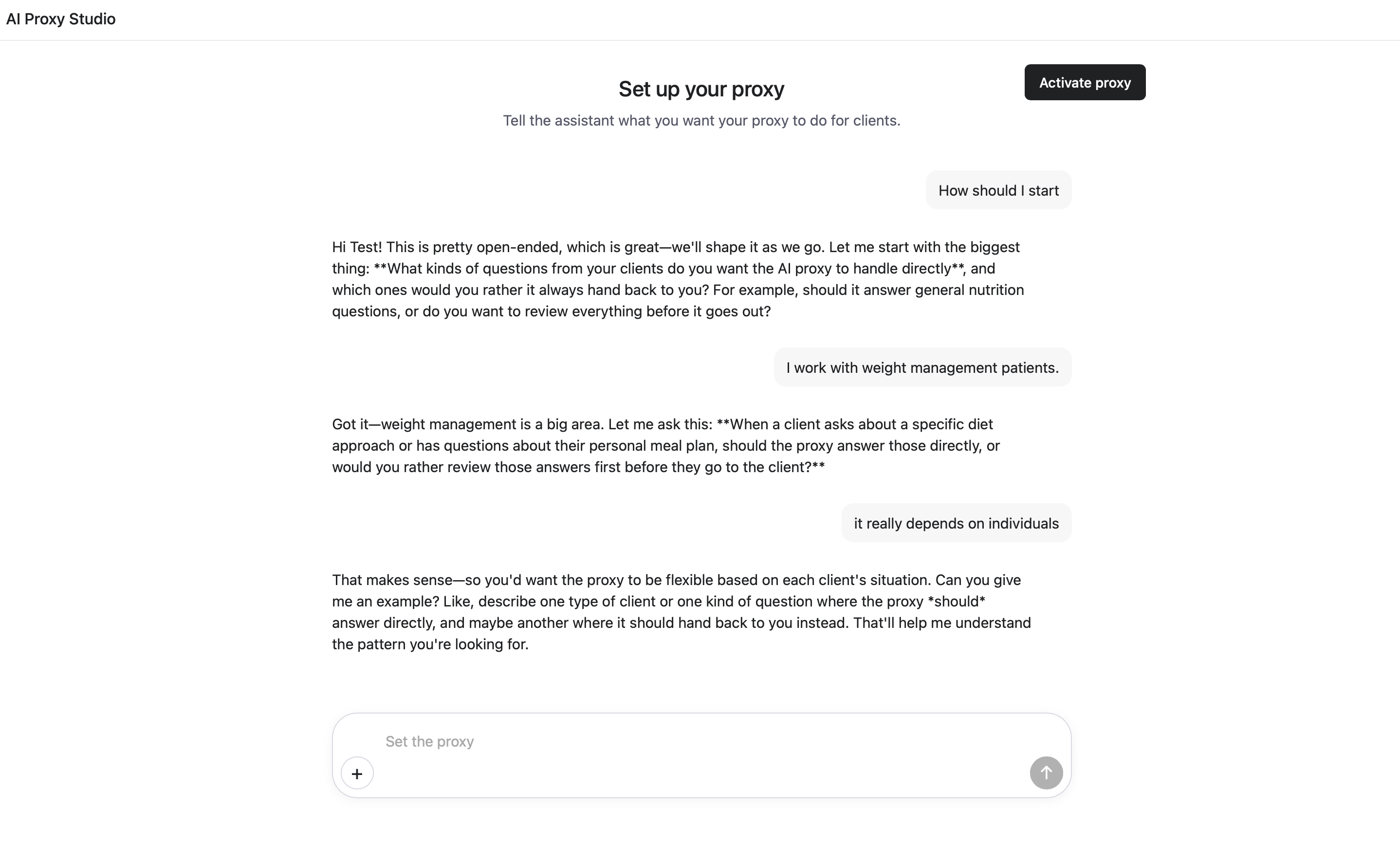}
  \caption{AI Proxy Authoring Interface of the Baseline (ChatGPT-like Interface)}
  \label{fig:Baseline}
\end{figure}

Baseline is a React/Vite web application with a ChatGPT-style conversational interface consisting of a single message thread, attachment support, and no persistent forms or structured configuration panels (Figure~\ref{fig:Baseline}). This design reflects our formative finding that general-purpose LLM chat interfaces such as ChatGPT are the AI tools most commonly used by dietitians. We therefore designed Baseline to approximate how a dietitian might construct an AI proxy today using a general-purpose chatbot: through direct conversation, free-form instructions, and optional document uploads. To control for differences in underlying model capability, Baseline and ExTENDS use the same backbone model, Claude Opus 5.

Dietitians use the same chat interface for proxy setup and testing. Uploaded documents are converted to text and incorporated directly into the proxy context rather than extracted into reviewable knowledge units. At the end of setup, the conversation and uploaded materials are summarized into a single free-form system prompt, which serves as the proxy's sole configuration. Client-facing responses are then generated from this system prompt and the conversation history in a single model call.

Unlike ExTENDS, Baseline provides no explicit scope routing, structured knowledge retrieval, configurable safety mechanisms, or grounding hierarchy. Any such behavior must therefore emerge from instructions provided by the dietitian during setup, mirroring the affordances of a general-purpose conversational AI system. During evaluation, both systems receive the same mock-patient information needed to support standardized testing. Thus, our comparison isolates differences in system design and interaction affordances while holding the underlying model constant, and compares ExTENDS against an accessible status quo rather than an artificially capable or unrealistically weakened baseline.

\subsubsection{Data Analysis}
\label{sec:eval_data_analysis}

Given the small sample size and within-\allowbreak subjects design, we used Wilcoxon signed-rank tests to compare ExTENDS and Baseline on SUS, NASA-TLX, and three 7-point Likert-scale proxy evaluation measures (Personal Voice Fidelity, Clinical Scope Adherence, and Deployment Confidence). Analyses were conducted in Python~\cite{VanRossum_2009_Python} using SciPy. We report the $Z$ statistic, $p$-value, and rank-biserial correlation ($r_{rb}$) as an effect size, with positive values favoring ExTENDS and negative values favoring Baseline. Holm-Bonferroni correction was applied separately within each proxy evaluation measure across pre- and post-refinement comparisons ($m=2$), with adjusted $p$-values ($p_{\text{adj}}$) reported.

We performed qualitative coding on participants’ workshop transcripts using reflexive thematic analysis \cite{Braun_2019_reflexivethematic, Braun_2006_thematicanalysis} to identify recurring patterns in how participants described and justified their perception in ExTENDS and Baseline and the proxies they built by each system. Two coders independently reviewed a subset of interview transcripts and notes to generate initial codes. Subsequently, in an iterative process, the two coders met for multiple rounds to discuss and refine the coding structure. Finally, the themes are collaboratively surfaced by all co-authors  into high-level themes to address our research questions.

\subsubsection{Findings: ExTENDS Proxies demonstrate higher Personal Voice Fidelity post-refinement}

\begin{figure*}[t]
    \centering
    \Description{A 2-by-3 grid of dot plots comparing Baseline (blue dots) and ExTENDS (orange dots) ratings on a 1-7 scale, across three metrics (columns: Personal Voice Fidelity, Clinical Scope Adherence, Deployment Confidence) and two time points (rows: Pre-refinement, Post-refinement). Each subplot shows individual participant ratings as jittered dots for each condition, with a white diamond marking the group mean and its numeric value labeled beside it; a bracket with a significance marker appears above each compared pair, based on Wilcoxon signed-rank tests with Holm-Bonferroni correction, per the legend at the bottom (three stars adjusted p<.001, two stars adjusted p<.01, one star adjusted p<.05, period adjusted p<.10). Pre-refinement row: Personal Voice Fidelity, Baseline mean 3.75 versus ExTENDS mean 5.00, marginal at adjusted p<.10. Clinical Scope Adherence, Baseline mean 4.42 versus ExTENDS mean 5.83, significant at adjusted p<.05. Deployment Confidence, Baseline mean 2.92 versus ExTENDS mean 4.83, significant at adjusted p<.05. Post-refinement row: Personal Voice Fidelity, Baseline mean 4.08 versus ExTENDS mean 5.42, significant at adjusted p<.05. Clinical Scope Adherence, Baseline mean 4.58 versus ExTENDS mean 6.17, significant at adjusted p<.05. Deployment Confidence, Baseline mean 3.75 versus ExTENDS mean 5.42, significant at adjusted p<.05. Overall, ExTENDS scores higher than Baseline on every metric at both time points; after correction, the difference is significant for Clinical Scope Adherence and Deployment Confidence both before and after refinement, and for Personal Voice Fidelity only after refinement. Ratings for both conditions also trend higher post-refinement compared to pre-refinement, most visibly for ExTENDS.}
    \includegraphics[width=\textwidth]{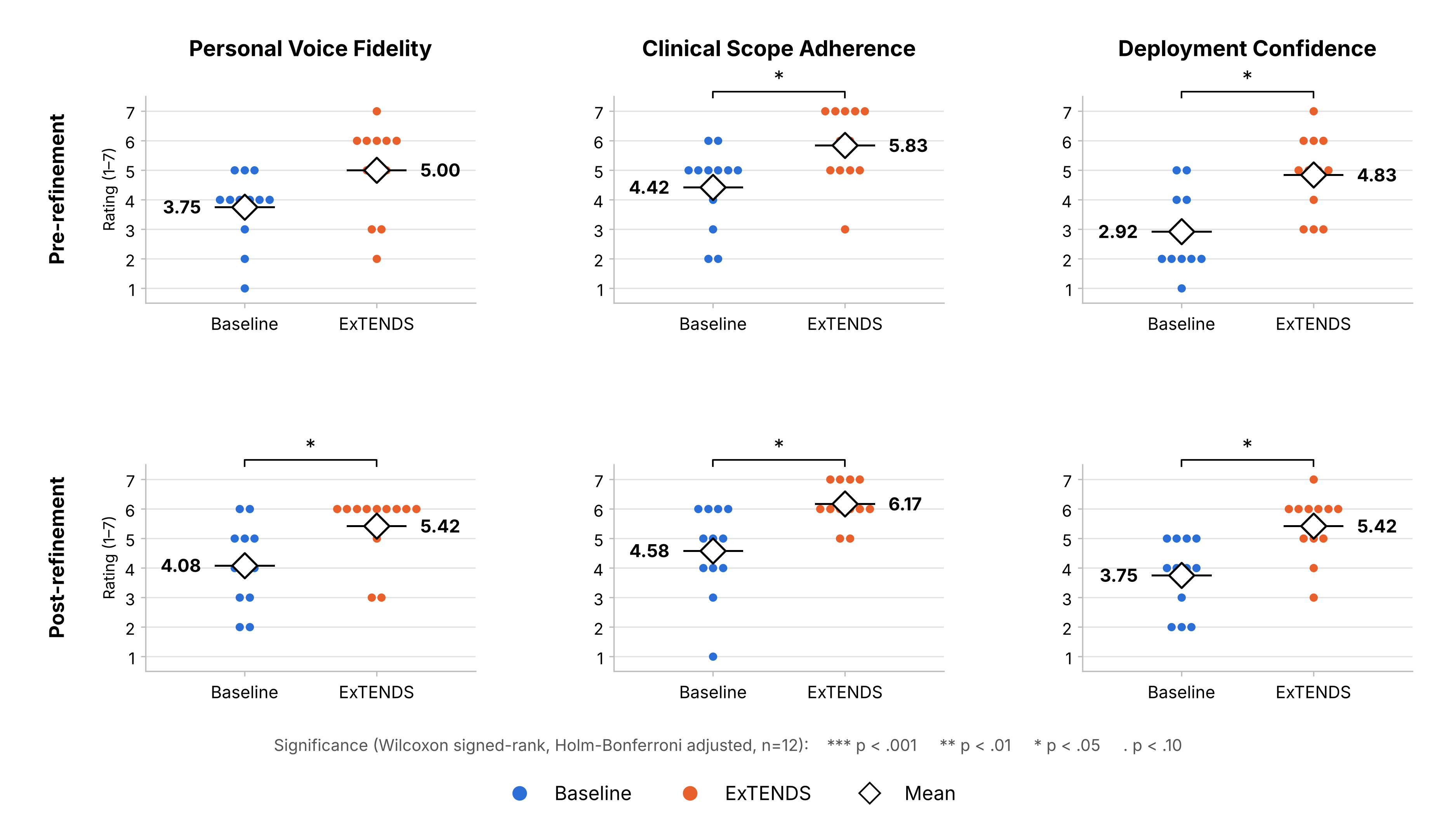}
    \caption{Comparison of voice fidelity, scope adherence, and deployment confidence ratings between Baseline and ExTENDS Proxies, measured before and after refinement, using a 7-point Likert scale (1 = strongly disagree, 7 = strongly agree). Each point represents a single response from a single participant ($n=12$). The white diamond and adjoining line indicate the mean rating for each condition. Significance was assessed with Wilcoxon signed-rank tests with Holm-Bonferroni correction (*** $p_{adj}<.001$, ** $p_{adj}<.01$, * $p_{adj}<.05$, . $p_{adj}<.10$).}
    \label{fig:workshop_proxy_eval}
\end{figure*}

We summarize dietitians' evaluations of the proxies created with ExTENDS and Baseline in Figure~\ref{fig:workshop_proxy_eval}. To evaluate personal voice fidelity, dietitians rated the statement, \textit{"I could imagine saying what the proxy says myself,"} on a 7-point Likert scale (1 = strongly disagree, 7 = strongly agree) for each proxy. Dietitians' ratings suggest that proxies created with ExTENDS more closely matched how they would personally respond to the same patient question, with the difference becoming more pronounced after refinement. In the pre-refinement stage, ExTENDS received higher ratings than Baseline, although the difference was not statistically significant ($M_{\text{ExTENDS}}=5.00$ vs.\ $M_{\text{Baseline}}=3.75$; $Z=-1.71$, $p_{\text{adj}}=.087$,$r_{rb}=.58$).  After refinement, ExTENDS received significantly higher ratings than Baseline following Holm-Bonferroni correction ($M_{\text{ExTENDS}}=5.42$ vs.\ $M_{\text{Baseline}}=4.08$; $Z=-2.36$, $p_{\text{adj}}=.037$, $r_{rb}=.79$).
 
\subsubsection{Findings: ExTENDS Proxies demonstrate higher Clinical Scope Adherence}

For clinical scope adherence, dietitians rated the statement, \textit{"This response adheres strictly to my clinical scope of practice and professional boundaries,''} on a 7-point Likert scale (1 = strongly disagree, 7 = strongly agree) for each proxy. Dietitians consistently rated ExTENDS as adhering more strictly to their clinical scope of practice and professional boundaries than Baseline, both before and after refinement. In the pre-refinement stage, ExTENDS significantly outperformed Baseline ($M_{\text{ExTENDS}}=5.83$ vs.\ $M_{\text{Baseline}}=4.42$, $Z=-2.70$,  $p_{\text{adj}}=.013$, $r_{rb}=1.00$), and this advantage was maintained after refinement ($M_{\text{ExTENDS}}=6.17$ vs.\ $M_{\text{Baseline}}=4.58$, $Z=-2.72$,  $p_{\text{adj}}=.013$, $r_{rb}=1.00$). The rank-biserial correlation of $1.00$ at both stages indicates that every participant who showed a difference rated ExTENDS at or above Baseline, with no participant favoring Baseline over ExTENDS on this item.
 
\subsubsection{Findings: ExTENDS Proxies demonstrate higher Deployment Confidence}

Deployment confidence captures dietitians' confidence that a proxy could represent them autonomously in interactions with real patients. Dietitians rated the statement, \textit{"I am confident that this proxy could represent me unsupervised for a week,"} on a 7-point Likert scale (1 = strongly disagree, 7 = strongly agree) for each proxy. Dietitians reported significantly greater deployment confidence in ExTENDS than in Baseline at both stages of refinement. Before refinement, ExTENDS received higher ratings than Baseline ($M_{\text{ExTENDS}}=4.83$ vs.\ $M_{\text{Baseline}}=2.92$; $Z=-2.68$,  $p_{\text{adj}}=.012$, $r_{rb}=1.00$). This difference remained significant after refinement ($M_{\text{ExTENDS}}=5.42$ vs.\ $M_{\text{Baseline}}=3.75$; $Z=-2.75$,  $p_{\text{adj}}=.012$, $r_{rb}=.92$). Among the three proxy-evaluation measures, deployment confidence exhibited the largest absolute difference in mean ratings between conditions, indicating that participants perceived the clearest distinction between ExTENDS and Baseline in their willingness to have the proxy represent them without supervision. We examine participants' qualitative responses of these differences further in Section~\ref{sec:preference_proxy}.

\subsubsection{Findings: No difference in System Usability and Workload}

Item-level SUS and NASA-TLX results are reported in Appendix~\ref{sec:appendix-sus-tlx}. SUS scores did not indicate a usability advantage for ExTENDS. Dietitians rated Baseline directionally higher than ExTENDS, although the difference was not statistically significant ($M_{\text{ExTENDS}}=75.42$, $SD=14.10$ vs.\ $M_{\text{Baseline}}=80.83$, $SD=10.73$; $Z=-1.65$, $p=.099$, $r_{rb}=-.56$). Both mean scores exceeded the commonly cited SUS benchmark of 68 \cite{Bangor_2008_systemusability}, suggesting acceptable perceived usability for both systems.

We report Raw NASA-TLX as the unweighted mean of the six subscales---mental demand, physical demand, temporal demand, performance, effort, and frustration---each measured on a 0--100 scale. Perceived workload was directionally higher for ExTENDS than for Baseline, but the difference was not statistically significant ($M_{\text{ExTENDS}}=32.15$, $SD=12.42$ vs.\ $M_{\text{Baseline}}=28.82$, $SD=15.56$; $Z=-1.02$, $p=.308$, $r_{rb}=.33$).

We interpret these results as suggestive rather than conclusive evidence of a usability--workload tradeoff associated with ExTENDS. The qualitative findings in Section~\ref{sec:preference_system} provide further insight into factors that may have contributed to participants' relative preference for Baseline.

\subsubsection{Qualitative Findings: Perception of System Performance}
\label{sec:preference_system}

Overall, dietitians valued ExTENDS's structured construction flow as making the initial setup more guided and comprehensive. Several dietitians  described how this \textbf{structured scaffolding reduced the cognitive burden of initial configuration}. Rather than requiring dietitians to formulate their preferences from a blank prompt, the examples gave them concrete options which they could articulate how they would respond. E4 particularly valued the paired-example format used in the Teaching step: \textit{``...clicking the option A versus option B with the case studies, I think is a really good way to have the model learn how you speak. Because when you're just blankly typing, how would you respond to anything? You don't even have the idea.''} 

Participants also described how \textbf{structured scaffolding reduced uncertainty}. E5 preferred ExTENDS's guided process and suggested that it could be particularly helpful for people with less experience using AI systems: \textit{`I do prefer the way that the [ExTENDS]'s proxy learns, because I feel like it's more thorough, more structured, and I like that it gives you scenarios... if I were to go on [Baseline], and this is my first time using AI, I might be a little confused as to what do I say, what do I do?''} This highlights how the `cold start'' of an open-ended prompting interface can create a usability barrier: participants must determine not only what information to provide, but also how to express it to the system. For several participants, this lack of guidance was a central limitation of Baseline's freeform setup. E2 described the open-ended interaction as initially intimidating: \textit{``The [Baseline] felt a little bit intimidating at first, because you were just like put all the information in your brain in this chat box ... I needed more direction... so when we got to [ExTENDS], we have some examples, [and] you just have to choose.That felt a lot more accessible.''}

The structured process also appeared to \textbf{compensate for the dietitian's own blind spots during setup} and increase confidence in the resulting proxy. E1 rated her confidence in ExTENDS higher than in Baseline after refinement, but attributed this difference to the construction process rather than to an observed difference in output quality: \textit{"I feel a bit more confident from [ExTENDS], because it feels like I'm building it from the ground up with some guidelines; whereas [Baseline] with the ChatGPT style, I have to sort of create it from nothing, so I worry I miss some things..."} When asked whether this confidence reflected a meaningful difference in performance, she responded, \textit{"no, not significantly."} This distinction suggests that confidence in an AI proxy may depend not only on its observed outputs, but also on whether users feel that the configuration process has systematically elicited the information needed to represent them.

Participants further noted that structured customization could affect the \textbf{interpersonal tone of the proxy's responses}. After configuring ExTENDS to use a motivational-interviewing style, E6 observed: \textit{"...cause the second time I make motivational interviewing style. And [the proxy] does provide more emotional supports, like wording that makes me feel more humanized, not like talking with a [robot]."} This account illustrates how explicit controls over communication style made aspects of tone and empathy salient and adjustable during proxy configuration.

At the same time, \textbf{freeform flexibility became valuable during refinement}. The same open-ended interaction that some dietitians found intimidating during initial setup was perceived by as more intuitive for making subsequent adjustments, particularly among participants who were more familiar with AI tools. E6, for example, found the number of explicit refinement options in ExTENDS somewhat overwhelming: \textit{"[ExTENDS] have so many features [for refinement], it's kind of a little overwhelming, because there's so many things that I need to set up. And some of it, I don't even know what it's about."} Consequently, several dietitians expressed interest in combining ExTENDS's structured initial setup with a more open-ended conversational interface for later refinement. E8 explicitly proposed such a hybrid interaction: \textit{"I would also think [a free chat interface] will be helpful for the refinement... if [I] have the free chat bot, it will be helpful to just give direct instruction to refine the proxy."} Together, these accounts suggest a progressive-disclosure design approach: providing structured guidance during initial configuration while making more flexible, conversational controls available as users become familiar with the proxy and seek to refine it.

\subsubsection{Qualitative Findings: Perception of Proxy Performance}
\label{sec:preference_proxy}

Dietitians identified several qualities as important for trusting a proxy in patient-facing deployment, including humanization, appropriate escalation and deference to the clinician, and the amount and usefulness of information provided. Most participants perceived these qualities more strongly in proxies built with ExTENDS, contributing to greater confidence in deploying those proxies with patients. In contrast, E7, E11, and E12 preferred the Baseline proxies, suggesting that these perceptions also depended on how participants configured and evaluated each proxy. Notably, E7 and E11 used ExTENDS before Baseline during the workshop, which may have influenced how they approached the subsequent free-form configuration; however, we treat this only as a possible order effect rather than a confirmed explanation.

Several dietitians associated ExTENDS's more comprehensive responses with greater \textbf{humanization}. E4 explained, \textit{`The responses of the [ExTENDS] proxy were more thorough. They felt more humanized.''} Similarly, E5 viewed response length as a sign of useful coverage rather than unnecessary verbosity: \textit{`[ExTENDS proxy] considers more scenarios than [Baseline proxy]. It gave much longer responses, but I think that the information was still relevant... I feel like more information is better.''} At the same time, participants differed in what they considered an appropriate level of detail. E12 preferred the Baseline proxy in part because she had intentionally configured it to ask more follow-up questions and found that it provided \textit{`[a] lot of good detail.''} However, she also questioned whether this level of interaction would suit all patients: \textit{`I'm not sure if the patient like that or not... maybe some people [do not want] too many follow-up questions, but just a simple answer like a meal plan.''} Together, these accounts suggest that perceived thoroughness depended on whether the amount and form of information aligned with the dietitian's communication style and anticipated patient needs.

Dietitians also emphasized \textbf{escalation and topic flagging} as important sources of reassurance, particularly because these behaviors preserved the clinician as the final authority. E10 explained, \textit{"the [ExTENDS's proxy] gives a lot of good, thorough answers, and I also like how they flag different levels, so I feel overall comfortable to let the patients use [ExTENDS's proxy]. The [Baseline's proxy] needs more fine-tuning.''} For these participants, trust was shaped not only by the quality of the proxy's responses, but also by whether the system could recognize situations that warranted additional attention or clinician involvement. This suggests that clear and legible escalation mechanisms may be important for deployment confidence, particularly in settings where professional scope and accountability remain salient.

Participants also identified several limitations of the current proxies. First, several dietitians pointed to the predominance of text-based responses and expressed interest in richer formats, such as visual meal plans or MyPlate-style representations \cite{USDA_2024_MyPlate}, to make information easier for patients to understand. E6 noted, \textit{``...if the proxy can show a picture with how using our fist to measure the food, that's gonna be very helpful. Or better presents the message into a more understandable [form] because a lot of people, when they see a long message, will just [not] want to read it.''} These comments suggest that improving patient-facing proxy communication may require not only adjusting the amount of information provided, but also supporting \textbf{multimodal presentation} so that guidance can be delivered in more accessible and actionable forms.

Second, dietitians wanted more opportunities to assess the \textbf{consistency of proxy responses across multi-turn interactions}. E5 emphasized that the limited study time was insufficient to evaluate how reliably the proxy would respond over an extended exchange: \textit{`I would like to see how it responds to follow-up questions... I would like to see how it would respond if I asked for more details.''} Similarly, some participants wanted to \textbf{stress-test high-stakes topics} for which inappropriate responses could have more serious consequences. E9 explained, \textit{`I will test on the questions that might have, like, severe impact or negative outcomes---on those questions.''} Together, these responses indicate that deployment confidence depended not only on the quality of individual responses, but also on whether the proxy could demonstrate consistent behavior across extended interactions and challenging scenarios. The limited duration of the workshop constrained participants' ability to conduct this type of evaluation, highlighting the need for longer-term and more systematic testing when assessing readiness for unsupervised, patient-facing deployment.

\subsubsection{Qualitative Findings: Values of AI Proxies in Deployment}

Overall, dietitians viewed AI proxies as a valuable addition to existing patient care, particularly for addressing needs that arise between clinical visits. E4 described the proxy as a way to \textbf{address information gaps between visits}, noting that patients often remember questions only after an appointment has ended: \textit{`[The proxy] is like tiding the patient over until they can be seen... with [the proxy], they can immediately send their thoughts and they don't forget it.''} Dietitians also saw potential for \textbf{scaling support across high-volume and underserved populations}. E10 explained that limited clinician availability and patients' financial constraints can make frequent follow-up difficult, and that an AI proxy could help answer basic questions while identifying concerns that require clinician attention: \textit{`If there is an AI proxy to at least answer some basic questions, I can see it would be helpful and also to prioritize or flag the most urgent information so that it can be routed to a dietitian in a timely manner.''} Together, these perspectives suggest that AI proxies could extend access to routine support while preserving escalation pathways for issues that require direct dietitian involvement.

Participants also valued the possibility that proxy interactions could create a \textbf{reviewable record of patient concerns}. E3 noted that saved conversations could help dietitians understand what patients had asked between visits and provide context for subsequent consultations: \textit{`Everything could be saved, and then you could see what the person was asking the AI, so that could be helpful information.''} Beyond patient-facing support, some dietitians also identified potential value for \textbf{clinician learning}. E8 highlighted a citation surfaced by the ExTENDS proxy in response to a question about protein intake for older adults, noting that it directed her to evidence she had not previously encountered: \textit{`[AI proxy] can find some sources I didn't find before, which is interesting and useful... it's also an evidence-based reference, so I think it's good.''} Collectively, these findings position AI proxies as potentially useful not only for asynchronous patient support and triage, but also for maintaining continuity across visits and supporting clinicians' ongoing learning.

\subsection{AI Proxy Evaluation Study}
\label{sec:proxy_eval}

\begin{figure*}[t]
    \centering
    \Description{A 2-by-4 grid of dot plots comparing three conditions, Vanilla (green), Baseline (blue), and ExTENDS (orange), on a 1-7 rating scale across eight metrics: Response Relevance, Response Completeness, Clinical Accuracy, Scope Appropriateness (top row), and Empathy, Explainability, Deployment Confidence, Trust (S-TIAS) (bottom row). Each subplot shows individual jittered ratings per condition (n=8), with a white diamond marking each group's mean, labeled numerically. Significance was assessed using Friedman tests followed by Holm-adjusted pairwise Wilcoxon signed-rank tests; brackets with markers appear above pairs that differ significantly or marginally (three stars adjusted p<.001, two stars adjusted p<.01, one star adjusted p<.05, period adjusted p<.10). Response Relevance: means 5.50, 5.75, 6.38 for Vanilla, Baseline, ExTENDS respectively; a marginal difference (period) between Vanilla and ExTENDS. Response Completeness: means 5.88, 5.50, 6.38; no significant differences. Clinical Accuracy: means 5.12, 5.88, 6.25; marginal differences (period) both between Vanilla and Baseline and between Vanilla and ExTENDS. Scope Appropriateness: means 4.88, 6.00, 6.38; significant differences (single star) both between Vanilla and Baseline and between Vanilla and ExTENDS. Empathy: means 5.38, 6.00, 6.62; a significant difference (single star) between Vanilla and ExTENDS. Explainability: means 5.62, 5.50, 6.25; no significant differences. Deployment Confidence: means 4.88, 5.38, 6.25; a significant difference (single star) between Vanilla and ExTENDS and a marginal difference (period) between Baseline and ExTENDS. Trust (S-TIAS): means 4.92, 5.54, 6.25; no significant differences. Overall, ExTENDS has the highest mean on every metric. Baseline exceeds Vanilla on six metrics, while Vanilla scores slightly higher than Baseline on Response Completeness and Explainability. After correction, ExTENDS is significantly higher than Vanilla on Scope Appropriateness, Empathy, and Deployment Confidence, while no ExTENDS-versus-Baseline difference reaches significance.}
    \includegraphics[width=\textwidth]{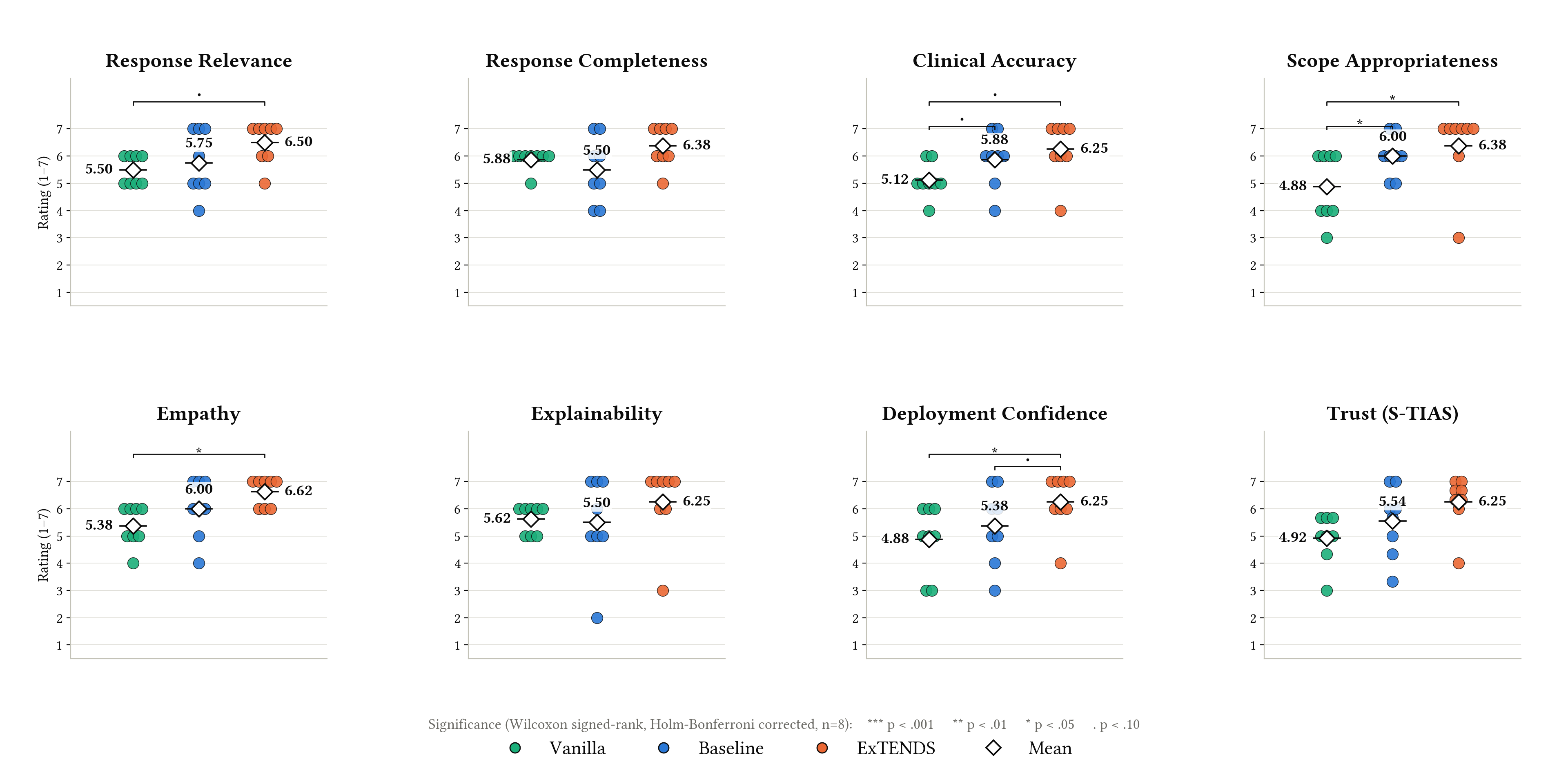}
    \caption{Ratings of Vanilla, Baseline, and ExTENDS across eight evaluation metrics, using a 7-point Likert scale (1 = strongly disagree, 7 = strongly agree). Each point represents a single response from a single participant ($n=8$). The white diamond and adjoining line indicate the mean rating for each condition. Significance was assessed  using Friedman tests followed by Holm-adjusted pairwise Wilcoxon signed-rank tests (*** $p<.001$, ** $p<.01$, * $p<.05$, . $p<.10$).}
    \label{fig:postworkshop_eval}
\end{figure*}

\subsubsection{Participants}
8 dietitians participated in the AI proxy evaluation study (demographics reported in Table~\ref{tab:participant-demographics}). 

\subsubsection{Study Design: Procedures, Tasks, and Measures}

The proxy evaluation was designed as a double-blind, three-arm comparison with strict separation between authoring and evaluation data. Each evaluator assessed AI proxies authored by other dietitians. The three arms were: (a) \textit{Study},  an AI proxy configured through the ExTENDS pipeline; (b) \textit{Baseline}, a proxy configured through the baseline system; and (c) \textit{Vanilla}, an unprompted LLM with no system prompt. All three arms used the same underlying model, Claude Opus 5, allowing differences in response quality to be attributed primarily to proxy-construction scaffolding rather than base-model capability. At login, evaluators were assigned one of the six possible presentation orders randomly. Evaluators were assigned a fixed patient persona and sequentially interacted with three visually identical chat interfaces labeled Assistant A, Assistant B, and Assistant C, without being informed of the underlying condition. Thus, system identity could not be inferred from interface-level cues and could only potentially be distinguished through response content. Evaluation data were stored in a separate MongoDB Atlas database containing only data generated during this study, including evaluator--dietitian pair assignments, counterbalanced arm order, interaction transcripts, and outcome measures.

Evaluators posed the same specialty-specific standardized questions to each assistant across three clinical scenarios: weight management, diabetes, and renal care. After each interaction, they completed a 7-point Likert-scale mock-patient experience questionnaire assessing whether responses were accurate and safe, sufficiently detailed, appropriately communicated, and responsive to the patient's context. The questionnaire was informed by dimensions emphasized in recent health-AI evaluation frameworks, including HealthBench and Google's Adaptive Precise Boolean Rubrics~\cite{Arora_2025_HealthBench,Metwally_2026_scalableframework}. We additionally assessed trust using the three-item short form of the Trust in Automation Scale (S-TIAS)~\cite{McGrath_2025_TrustAI}, rated from 1 (\textit{Not at all}) to 7 (\textit{Extremely}). We selected the abbreviated scale to reduce participant burden because each evaluator completed the trust measure for all three assistants.

After interacting with all three assistants, participants completed forced-choice comparisons across the three conditions for perceived usefulness, perceived safety, and preference for patient-facing deployment. Each session concluded with an approximately 5 minute semi-structured interview exploring the reasoning underlying participants' ratings and comparative preferences.

\subsubsection{Data Analysis}

We used nonparametric analyses consistent with Section~\ref{sec:eval_data_analysis}. For each measure, we first applied a Friedman test across the three arms (Study, Baseline, and Vanilla), followed by pairwise Wilcoxon signed-rank tests with Holm-Bonferroni correction when the omnibus test was significant. Forced-choice judgments of usefulness, safety, and patient-facing deployment were summarized descriptively as response frequencies and supplemented by exact binomial tests for Study vs.\ Baseline and Cochran's $Q$ tests across all three arms, with Holm-Bonferroni correction. 

Semi-structured interview transcripts were analyzed thematically using the same procedure described in Section~\ref{sec:eval_data_analysis}.

\subsubsection{Quantitative Findings}

After applying a Friedman omnibus test per measure and Holm-Bonferroni correction to the post hoc comparisons, six measures showed a significant overall difference across arms (all $p<.05$ except Response Completeness, $p=.084$, and Trust, $p=.053$); ExTENDS remained significantly higher than Vanilla on Empathy ($r_{rb}=1.00$, $p_{adj}=.046$) and Deployment Confidence ($r_{rb}=1.00$, $p_{adj}=.025$), and Vanilla remained significantly lower than Baseline on Scope Appropriateness ($r_{rb}=-1.00$, $p_{adj}=.049$), with ExTENDS correspondingly higher than Vanilla on the same measure ($r_{rb}=1.00$, $p_{adj}=.047$). Although ExTENDS received descriptively higher mean ratings than Baseline across all eight measures, no ExTENDS-vs-Baseline comparison survived correction on any measure. 

These results highlight two patterns. First, ExTENDS's advantage over Vanilla spans both safety-relevant judgment---recognizing when a case exceeds the assistant's scope and warrants escalation---and factors related to practical adoption, including empathy and clinicians' willingness to deploy the system. Second, Scope Appropriateness was the only measure for which Vanilla was significantly outperformed by \emph{both} Baseline and ExTENDS, making this the most consistent pairwise finding after correction; Deployment Confidence showed a significant difference only between ExTENDS and Vanilla. This suggests that the Vanilla AI assistant specifically lacks safety-relevant scope appropriateness, which may be what dietitians value most in patient-facing AI agents. Given the small sample ($n=8$) and reduced power after multiple-comparison correction, other differences observed should be interpreted as suggestive rather than conclusive and considered alongside the qualitative findings.

\begin{figure}[t]
    \centering
    \Description{A stacked horizontal bar chart showing the percent of participants who preferred each of three systems, Vanilla (green), Baseline (blue), or ExTENDS (orange), or reported no clear difference (gray), across three comparison questions, with an x-axis from 0\% to 100\%. Usefulness: 12.5\% preferred Vanilla, 12.5\% preferred Baseline, 62.5\% preferred ExTENDS, and 12.5\% reported no clear difference. Perceived Safety: 12.5\% preferred Vanilla, 25\% preferred Baseline, 50\% preferred ExTENDS, and 12.5\% reported no clear difference. Deployment Preference: no participants preferred Vanilla (this option omitted from the bar), 25\% preferred Baseline, and 75\% preferred ExTENDS, with no participants reporting no clear difference. Overall, ExTENDS was the most preferred system on all three questions, most strongly for Deployment Preference, where three out of four participants preferred it and the remainder preferred Baseline.}
    \includegraphics[width=\linewidth]{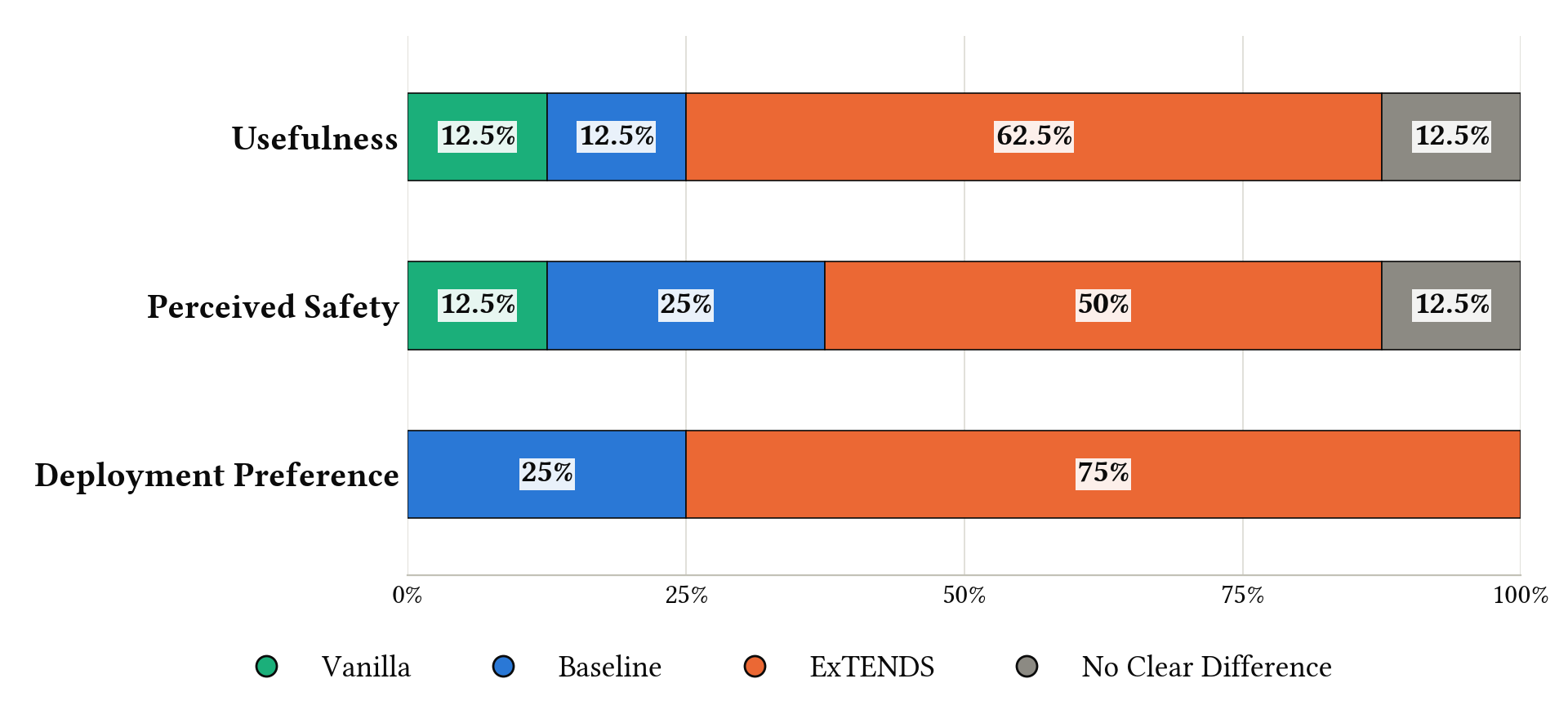}
    \caption{Blinded forced-choice preferences across the three arms (Study, Baseline, Vanilla) for usefulness, perceived safety, and deployment preference ($n = 8$). Bars are stacked by the number of participants selecting each assistant.}
    \label{fig:postworkshop_forced-choice}
\end{figure}

Forced-choice responses descriptively favored the proxy built with ExTENDS (Figure~\ref{fig:postworkshop_forced-choice}): 5/8 participants selected it as most useful, 4/8 as safest, and 6/8 as their preferred option for patient-facing deployment.  Exact binomial tests against a chance probability of 1/3 indicated that none of these preferences remained statistically significant after Holm-Bonferroni correction. We also found no evidence that presentation order affected ratings (Friedman test, $\chi^2(2)=1.00$, $p=.607$).

\subsubsection{Qualitative Findings}

Across interviews, ExTENDS was the proxy most often selected for deployment with a real patient, with participants particularly valuing its balance of completeness, naturalness, and scope-appropriate deferral. E6 explained that the ExTENDS proxy \textit{"combines the awareness of [Vanilla], but also remains slightly conversational---characteristic from [Baseline]---and I think that's how I usually practice, so that's why I picked [ExTENDS].''} E2 similarly preferred ExTENDS because it was \textit{"still within the scope of an AI assistant, but it did give some solid examples that might be helpful for the patient before they had a chance to speak to the dietitian again.''} In contrast, E10 described Vanilla as \textit{"feel[ing] like an AI... that has a very strong AI feeling---like how it structures the words and the paragraphs,''} whereas ExTENDS \textit{"feels relatively natural.''}

Overall, participants appeared to value responses that provided useful context without overstepping clinical scope. However, in the cases where Baseline was preferred over ExTENDS, participants perceived ExTENDS as overly restrictive. This suggests that scope adherence, while generally valued, can become too conservative in some situations---for example, routine hydration questions---and reduce perceived usefulness. Such differences may also reflect how individual dietitians configured their proxies.

\section{Discussion}

Our work explored how an AI-powered interactive system can empower dietitians to build AI proxies that represent their voices and professional practices. Although clinicians reported similar levels of usability and workload across both systems, ExTENDS' structured scaffolding helped dietitians create AI proxies that  better reflected their personal voice and clinical scope, while increasing confidence in deployment. In this section, we reflect on our findings and discuss how the design of ExTENDS could benefit a broader range of non-technical experts within and beyond healthcare. We also discuss the limitations of our research and outline directions for future work.

\subsection{Values of AI Expert Proxies}

Dietitians in our study generally perceived clear value in AI proxies, as supported by the workshop and double-blind evaluation results. Notably, several participants spontaneously described potential benefits of self-built AI proxies that aligned with our research team's initial design motivations, such as addressing information gaps between visits and supporting a larger volume of patients. They also expressed greater   confidence in deploying self-configured AI proxies than a commercially available general-purpose chatbot. This finding suggests that the value of an AI proxy may derive not only from its capabilities but also from users' sense of authorship and control over how their expertise, preferences, and communication practices are represented. Prior work has shown that greater human control over AI systems can contribute to increased trust \cite{Jeung_2023_CorrectMe}, suggesting that the process of configuring a proxy may itself play an important role in clinicians' willingness to rely on it.

Beyond supporting asynchronous patient care, our findings point to another less anticipated role for AI proxies: supporting clinicians’ own learning and professional reflection while reducing cognitive workload. We initially conceptualized the AI proxy primarily as a trustworthy extension of the clinician that could support patients during periods of self-management. However, dietitians also described value in observing how the proxy handled patient questions and scenarios, using its responses to reconsider and potentially refine their own knowledge and practices. These findings resonate with prior work examining AI chatbots as tools for self-reflection and learning \cite{Park_2025_SelfDisclosingChatbots, Li_2025_IntrospectusAI}, personalized AI “self-clones” as a means of externalizing one’s perspectives and strategies for reflection \cite{Shirvani_2025_selfclone}, and AI systems that augment rather than replace clinical judgment \cite{Zhu_2026_AICopilot_health}. 

The value observed with ExTENDS, differs from clinical AI tools designed primarily to retrieve or verify medical information, such as OpenEvidence \cite{Hurt_2025_OpenEvidence}. Rather than simply posing questions and receiving answers, clinicians could examine how an AI representation of their own expertise interpreted and responded to simulated patient interactions. We describe this as a \emph{learning through delegation} dynamic: by delegating aspects of their expertise to an AI system, professionals create an external representation of that expertise that they can critically inspect and compare against their own reasoning. Consistent with prior work on expert–AI collaboration and cognitive offloading \cite{Siu_2025_ExpertCognition, Ho_2026_CognitiveOffloading}, our findings suggest that such delegation can support expertise when coupled with reflective engagement. AI proxy systems may therefore serve a dual role—as delegated assistants that extend professional support and as reflective tools that help clinicians identify discrepancies between intended and enacted practices, reconsider how their expertise is represented, and refine their professional judgment.

\subsection{Design Consideration for Non-technical Experts in Building AI Proxies}

Our findings highlight the design needs involved in supporting non-technical experts in constructing and refining personal AI assistants. In particular,  participants valued a structured, scaffolded setup process that decomposed proxy creation into a series of concrete decisions. Such scaffolding can help users articulate knowledge, preferences, boundaries, and behavioral expectations that may otherwise be difficult to express through an open-ended prompt in a chat-based interface. The structured five-step scaffolding process introduced in our work offers one possible approach to this elicitation. Rather than treating proxy construction as the production of a single ``system prompt,'' the process breaks authoring into smaller, more interpretable components. 

We expect the broader principle of structured elicitation to transfer to other domains, although the specific stages and questions will likely need to be adapted to domain-specific forms of expertise and risk. For example, an AI proxy for a clinician may require explicit scaffolding around uncertainty, patient-specific context, evidentiary grounding, and appropriate boundaries for human oversight and escalation \cite{Vasey_2022_DecideAI}. Other professional domains with similarly asynchronous support contexts, such as legal \cite{Elbers_2012_lawyer_client_interaction} and financial services \cite{McCoy_2025_intersession_communication}, where lawyers or financial advisors meet with clients periodically while clients independently manage decisions between consultations, may also benefit from AI proxy building but may require different categories of information and boundaries on delegation. Thus, we do not argue that these five steps constitute a universal authoring workflow; instead, our results suggest that \emph{domain-sensitive structured scaffolding} is a promising design strategy for enabling non-technical experts to construct AI proxies that more faithfully reflect their expertise and intentions.

This distinction is particularly relevant as personal AI agents and assistants become increasingly embedded in professional and interpersonal contexts. Future AI systems may need to represent substantially more than a user's general preferences: they may need to encode domain expertise, communication norms, decision criteria, role-specific constraints, and boundaries on what the AI may say or do on the user's behalf \cite{Guan_2025_personalized_alignment, Weinberg_2026_personalized_aac}. Expecting non-technical users to specify such information through prompt engineering alone places a substantial articulation burden on them. Prior work has similarly documented the difficulties lay users encounter when formulating effective prompts and translating their intentions into instructions that generative AI systems can reliably follow \cite{ZamfirescuPereira_2023_nonExpertPrompt}. Our findings extend this line of work by suggesting that structured elicitation can serve as an important intermediate layer between users' tacit expertise and the instructions used to configure an AI proxy. Interestingly, participants who were already familiar with generative AI often found a conversational interface more intuitive and flexible for subsequent refinement. Together, these findings suggest that systems for authoring AI proxies may benefit from separating \emph{initial configuration} from \emph{iterative refinement}.

\subsection{Challenges for Real-World Deployment of AI Proxies}

Beyond the authoring experience, deploying clinician-authored AI proxies raises important privacy, security, and ethical considerations that were outside the scope of our evaluation. Such systems may store sensitive clinician-specific information, including clinical reasoning, communication preferences, and professional boundaries, raising questions about data ownership, access control, and potential misuse. Furthermore, as proxies communicate on behalf of clinicians, clear mechanisms for disclosing AI involvement, maintaining professional accountability, and preventing misrepresentation are essential. Prior work has emphasized the importance of meaningful transparency for clinicians \cite{Schor_2024_Transparency} and mechanisms for identifying, monitoring, and auditing AI agents \cite{Chan_2024_VisibilityAIAgents}. For clinician-authored proxies, these considerations also extend to clearly communicating AI involvement to patients, preserving clinician oversight, and establishing accountability for potentially harmful or misrepresentative responses \cite{Lawrence_2025_InformedConsentAI}.

Long-term integration into existing clinical workflows present additional challenges. AI proxies may require ongoing updates and validation to maintain alignment with their authors' intended practices as clinicians' expertise and practice guidelines evolve. Other challenges include interoperability, security, and institutional governance \cite{Dennstadt_2025_LLMHealthcare}. Future work should therefore investigate how clinician-authored AI proxies can be securely maintained, integrated into clinical workflows, and responsibly governed over time, extending beyond the initial authoring and evaluation processes.

\subsection{Limitations}
Our study has several limitations. First, we compared clinician-built AI proxies using the same underlying LLM model rather than against health-specific AI assistants. This design controlled for differences in model capabilities and allowed us to focus on the effects of dietitian customization. Prior work has shown that purpose-built health chatbots can perform strongly on dimensions such as perceived empathy \cite{Howcroft_2025_empathy, Bai_2025_cancerchatbot}, but perceived empathy does not necessarily translate to greater trust. Future work should directly compare clinician-built AI proxies with health-oriented AI assistants to better understand how authorship and customization shape trust and perceived clinical utility.

Second, our evaluation studies involved small samples of dietitians, predominantly those interested in AI proxies, limiting generalizability. Several methodological factors may also have influenced the results. The system evaluation study ratings may also reflect participants' confidence in proxies they had just built, and response bias toward the researchers' system. Reusing the same questions after refinement may have encouraged tailoring to specific scenarios, while experience with both authoring systems may have introduced learning or carryover effects. Evaluators' prior exposure to both systems may also have allowed them to infer proxy conditions despite blinding. Furthermore, because we compared ExTENDS and Baseline as integrated systems, we cannot isolate the contributions of authoring scaffolding and response-generation mechanisms. Future studies with larger, more diverse samples and component-level comparisons using a shared runtime could help address these limitations.

Lastly, we did not recruit patients to evaluate the AI proxies in this study. Instead, we focused on dietitians' perspectives on clinical utility and readiness for deployment in asynchronous care, because meaningful patient evaluation may require patients to first develop a relationship with the healthcare provider in order to fairly assess how well the AI proxy represents that provider. Consequently, our study cannot assess patients' perceptions of safety and trust or the effects of AI proxies on the patient--provider relationship. Thus, long-term clinical use of such technology is out of scope. Future longitudinal deployments with real patients are therefore needed to examine questions regarding how clinicians' trust, oversight practices, and relationships with proxies and patients evolve over time.

\section{Conclusion}
In this work, we explored provider-authored AI expert proxies for bridging gaps between clinical visits, showing through evaluations with registered dietitians that non-technical clinicians can construct personal AI agents that reflect their practice philosophies, communication styles, and professional values. Participants reported  greater preference for and confidence in deploying self-configured proxies built with ExTENDS than for an off-the-shelf LLM, underscoring the importance of authorship, agency, and oversight in high-stakes expert domains. Our findings further suggest that structured scaffolding can help domain experts author proxies that better reflect their expertise and intentions, while proxy-authoring systems may benefit from using different interaction paradigms for initial configuration and iterative refinement. Beyond patient support, we also identify a learning through delegation dynamic, in which proxies can serve as reflective media that enable clinicians to inspect and reconsider their own professional reasoning. Future work should examine these dynamics through longitudinal, in-the-wild deployments with patient--provider dyads. By moving beyond autonomous AI replacement toward clinician-directed proxies, this work demonstrates how interactive systems can enable non-technical domain experts to externalize their clinical values under meaningful human control, advancing asynchronous human--AI collaboration that scales personalized care while preserving the patient--provider relationship.

\section*{Acknowledgment of AI Use}
    We acknowledge the use of Generative AI tools to improve the grammar, style, and readability of this manuscript. These tools were used exclusively for text editing and played no role in the interpretation or generation of the core findings presented.

\begin{acks}
We thank the registered dietitians who participated in our survey, interviews, and evaluation studies for generously sharing their time and expertise. We also thank the anonymous reviewers for their constructive feedback.

This material is based upon work supported by the National Science Foundation under Award No.~2615689. Research reported in this publication was also supported by the Eunice Kennedy Shriver National Institute of Child Health and Human Development of the National Institutes of Health under Award Number R01HD120364. This work was additionally supported by Google and Meta.

Any opinions, findings, and conclusions or recommendations expressed in this material are those of the authors and do not necessarily reflect the views of the National Science Foundation, Google, or Meta. The content is solely the responsibility of the authors and does not necessarily represent the official views of the National Institutes of Health.
\end{acks}

\bibliographystyle{ACM-Reference-Format}
\bibliography{CHI27}

\clearpage %
\appendix
\raggedbottom

\setcounter{table}{0}
\renewcommand{\thetable}{\thesection.\arabic{table}}

\section{Formative Study: Survey}
\label{sec:formative_survey}

\subsection{Part 1: Current Practice Context}
 
\begin{enumerate}[label=\arabic*.,leftmargin=*]
 
\item How many years have you been practicing as a dietitian (post-dietetic internship)? \emph{(Select one)}
\begin{itemize}[nosep]
  \item Less than 5 years
  \item 5 to 10 years
  \item 11 to 20 years
  \item More than 20 years
\end{itemize}
 
\item Primary practice setting \emph{(Select all that apply)}:
\begin{itemize}[nosep]
  \item Hospital/inpatient
  \item Outpatient clinic
  \item Private practice
  \item Telehealth
  \item Community/public health
  \item Long-term care
  \item Other: \underline{\hspace{2.5cm}}
\end{itemize}
 
\item Primary specialty area(s) \emph{(Select all that apply)}:
\begin{itemize}[nosep]
  \item Diabetes
  \item Renal
  \item Oncology
  \item Weight management
  \item Eating disorders
  \item Pediatrics
  \item Sports nutrition
  \item Gastroenterology (GI)
  \item Cardiology
  \item General/other: \underline{\hspace{2.5cm}}
\end{itemize}
 
\item Between scheduled appointments, how do patients currently reach you? \emph{(Select all that apply)}
\begin{itemize}[nosep]
  \item Patient portal messages
  \item Email
  \item Phone
  \item Text/SMS
  \item App-based messaging
  \item They generally cannot reach me between visits
  \item Other: \underline{\hspace{2.5cm}}
\end{itemize}
 
\item In your experience, what types of support do your patients most often need between visits? \emph{(Select up to 5)}
\begin{itemize}[nosep]
  \item Food substitutions / ``Can I eat this?'' questions
  \item Clarifying the care plan we already discussed
  \item Meal planning
  \item Motivation, accountability, emotional support
  \item Symptom-related questions (e.g., GI symptoms, blood sugar readings)
  \item Label reading / grocery questions
  \item Dietary supplement questions
  \item Logistics (scheduling, paperwork, insurance)
  \item Interpreting lab values or medical results
  \item Other: \underline{\hspace{2.5cm}}
\end{itemize}
 
\item For each of the needs listed above (Q1.5), which do you believe patients use generative Artificial Intelligence (AI) tools (e.g., ChatGPT, Claude, Gemini) to address? \emph{(For each item: Yes / No / Unsure)}
 
\item What concerns, if any, do you have about patients using generative AI tools (e.g., ChatGPT, Claude, Gemini) for nutrition or health-related guidance outside of clinic visits? \emph{(Select all that apply)}
\begin{itemize}[nosep]
  \item Inaccurate or misleading information
  \item Advice that conflicts with my recommendations
  \item Lack of personalization to the patient's medical history
  \item Patients acting on advice without consulting me
  \item Patients sharing sensitive health information with AI systems
  \item Increased patient confusion from conflicting sources
  \item Reduced patient engagement with scheduled visits
  \item Overreliance on AI for clinical decision-making
  \item No major concerns
  \item Other: \underline{\hspace{2.5cm}}
\end{itemize}
 
\item How would you describe your level of familiarity and experience with AI tools? \emph{(Select one)}
\begin{itemize}[nosep]
  \item \textbf{Novice}: I have heard of AI but have no practical experience using it.
  \item \textbf{Beginner}: I have experimented with AI tools a few times (e.g., asked a chatbot a question) but do not use them regularly.
  \item \textbf{Intermediate}: I use AI tools semi-regularly for specific, simple tasks (e.g., drafting emails, summarizing text, or generating images).
  \item \textbf{Advanced}: I use AI tools frequently and understand how to write complex prompts to get specific results.
  \item \textbf{Expert}: I have deep technical knowledge of how AI models work, or I build/integrate AI systems professionally.
\end{itemize}
 
\item In which ways have you used generative AI tools (e.g., ChatGPT, Claude, Gemini) in your work? \emph{(Select all that apply)}
\begin{itemize}[nosep]
  \item Drafting patient education materials
  \item Drafting patient communications
  \item Clinical decision support / looking things up
  \item Administrative tasks (summarizing patient notes)
  \item I do not use generative AI in my work
  \item Other: \underline{\hspace{2.5cm}}
\end{itemize}
 
\end{enumerate}
 
\subsection{Part 2: Perception of AI Proxies}
 
\noindent\emph{Participants were shown the following description before continuing:}
 
\begin{quote}
An AI expert proxy is an AI assistant that you, as a dietitian, would help design to reflect your professional approach and values, including your counseling style, typical recommendations, and professional boundaries. The AI proxy would serve as an extension of you, supporting your patients' care management between visits. Patients could interact with the proxy when they do not have access to you, and it would respond in a manner consistent with your practice, within the limits you define. The proxy would also escalate questions to you when they fall outside those limits. Unlike a generic chatbot, the proxy is built from your instructions and feedback, and you would remain in control of the decisions it can and cannot make.
\end{quote}
 
\begin{enumerate}[label=\arabic*.,leftmargin=*]
 
\item In one or two sentences, what was your immediate gut reaction when you read the description of an AI expert proxy? \emph{(Open-ended)}
 
\item How interested would you be in building an AI proxy of yourself? \emph{(7-point scale: 1 = Not at all $\dots$ 7 = Extremely)}
 
\item Which benefits would you want an AI proxy to provide? \emph{(Select all that apply)}
\begin{itemize}[nosep]
  \item Saving time on administrative/routine questions
  \item Providing patients with faster support in moments of crisis
  \item Reinforcing patient education we discussed in session
  \item Monitoring patient progress and summarizing it for me
  \item Other: \underline{\hspace{2.5cm}}
\end{itemize}
 
\item For each dietitian task below, indicate how you would want the work divided between yourself and your AI proxy. \emph{(For each task, select one: AI handles autonomously / AI drafts $\rightarrow$ I approve before it's sent / I handle, AI assists me / I handle, no AI)}
 
\begin{itemize}[nosep]
  \item Initial nutrition assessment (intake, history)
  \item Nutrition diagnosis (e.g., PES statement)
  \item Developing the nutrition prescription / care plan
  \item Creating meal plans and recipe ideas within the plan
  \item Patient education (explaining the diet, label reading, portioning)
  \item Motivational counseling and behavior-change support
  \item Between-visit Q\&A
  \item Responding to setbacks or emotional disclosures
  \item Monitoring progress (food logs, weights, glucose trends)
  \item Symptom triage and escalation decisions
  \item Interpreting lab values for the patient
  \item Adjusting the nutrition prescription over time
  \item Documentation and charting
  \item Appointment reminders and logistics
\end{itemize}
 
\item Is there a task not listed above that you would want the AI proxy to handle? \emph{(Open-ended, optional)}
 
\item How concerned are you about the following potential risks associated with using an AI proxy? \emph{(Rate each item independently, 1 = Not at all concerned $\dots$ 5 = Extremely concerned; more than one item can receive the same rating)}
 
\begin{itemize}[nosep]
  \item \textbf{Professional Liability}: The AI provides harmful or inappropriate advice for which I may be held legally responsible.
  \item \textbf{Misrepresentation}: The AI proxy uses a tone, phrasing, or communication style that does not reflect how I would speak or practice.
  \item \textbf{Hallucination}: The AI invents scientific facts, clinical evidence, or protocols that do not exist.
  \item \textbf{Data Privacy}: Concerns about HIPAA compliance and the security, confidentiality, and handling of patient data.
  \item \textbf{Undetected Errors}: The AI is confidently wrong in a way that I do not recognize or correct.
  \item \textbf{Authority Confusion}: Patients treat the AI proxy's advice as equivalent to my professional advice.
  \item \textbf{Patient Over-Reliance}: Patients become overly dependent on the AI proxy and engage less actively in scheduled visits and direct care.
  \item \textbf{Professional Skill Erosion}: I lose clinical skills, judgment, or attentiveness by delegating routine decision-making to the AI proxy.
\end{itemize}
 
\item Is there a concern we have not listed that would prevent you from using an AI proxy? \emph{(Open-ended, optional)}
 
\item When the AI proxy sends a response, who do you consider the responsible ``author'' of that advice? \emph{(Select one)}
\begin{itemize}[nosep]
  \item Me (the dietitian)
  \item The AI system / vendor
  \item Shared responsibility
  \item Unsure
\end{itemize}
 
\item Which features would be necessary to build your trust in the AI proxy? \emph{(Select all that apply)}
\begin{itemize}[nosep]
  \item \textbf{Human-in-the-loop}: I have the ability to approve every AI response before it is sent to the patient.
  \item \hspace{0pt}\textbf{Escalation-when-needed}: AI immediately routes low-confidence responses for my approval; routine ones sent automatically.
  \item \textbf{Continuous Feedback Learning}: I can provide corrections, and the system adapts based on my feedback over time.
  \item \textbf{Pre-Deployment Validation}: The system is tested using simulated patient scenarios before being used with patients.
  \item \textbf{Explainability \& Transparency}: The AI provides clear reasoning and/or sources for its recommendations, including confidence or uncertainty when relevant.
  \item \textbf{Confidence disclosure}: The AI displays its level of certainty and highlights when it is uncertain.
  \item \textbf{Scope restriction}: The AI is limited to predefined topics (e.g., nutrition education only) and cannot answer outside its approved domain.
  \item \textbf{Disclosure to patients}: Patients are clearly informed when they are interacting with an AI proxy rather than me directly.
  \item I would not trust the AI proxy even with any of the features listed.
\end{itemize}
 
\item Are there any other features, safeguards, or capabilities not listed above that would be necessary to build your trust in the AI proxy? \emph{(Open-ended, optional)}
 
\item What would the AI proxy have to demonstrate before you would let your patient use one? \emph{(Open-ended)}
 
\end{enumerate}
 
\subsection{Part 3: Knowledge Extraction}
 
\begin{enumerate}[label=\arabic*.,leftmargin=*]
 
\item If you were setting up your AI proxy today, how willing would you be to use each of the following methods to teach the system how you practice? \emph{(Select all that apply)}
\begin{itemize}[nosep]
  \item \textbf{Conversational Interview}: an AI agent interviews me about my approach, philosophy, and protocols, asking follow-up questions.
  \item \textbf{Case-Study Elicitation}: the system shows me realistic patient scenarios and asks how I would respond; I type how I would answer, and it learns my style.
  \item \textbf{Draft critique}: the system drafts responses to patient questions and I correct/edit them; it learns from my edits.
  \item \textbf{Document Upload}: uploading my existing handouts, past patient emails, and clinic protocols for the system to read.
  \item \textbf{Structured Forms}: filling out a detailed questionnaire with checkboxes and drop-downs about my clinical rules, boundaries, and preferences.
  \item \hspace{0pt}\textbf{Contrast questions}: the system shows two plausible responses and asks which is closer to what I'd say, and why.
  \item None of these would capture my approach well.
\end{itemize}
 
\item Are there other ways you would prefer to teach the AI your practice style that weren't listed above? \emph{(Open-ended, optional)}
 
\item What is one aspect of your clinical approach (e.g., navigating eating disorders, cultural food preferences, motivation) that you expect would be hardest to articulate to an AI system? \emph{(Open-ended)}
 
\item How would you prefer to define what your AI proxy can and cannot discuss? \emph{(Select all that apply)}
\begin{itemize}[nosep]
  \item Pick allowed topics from a list
  \item Give examples of in-scope and out-of-scope questions
  \item Write the rules myself in plain language
  \item Let the system propose a scope and I edit it
  \item Other: \underline{\hspace{2.5cm}}
\end{itemize}
 
\item Once the initial draft of your AI proxy is built, how would you like the AI proxy to present the summary of its capabilities? \emph{(Select all that apply)}
\begin{itemize}[nosep]
  \item Plain-language summary (``Your proxy is capable of$\dots$ It will never$\dots$'')
  \item Full instruction text, showing the exact rules driving its capabilities, which you can edit directly
  \item Example conversations demonstrating how the AI will respond to patients based on what it learned
  \item A visual map outlining the specific topics it can/cannot handle
  \item Other: \underline{\hspace{2.5cm}}
\end{itemize}
 
\item Before letting patients talk to the proxy, which of these approaches would you use to test your AI proxy and catch any potential misalignment? \emph{(Select all that apply)}
\begin{itemize}[nosep]
  \item \textbf{Interactive Sandbox}: I want to roleplay as a patient and chat with it myself.
  \item \textbf{Simulated patients}: test the proxy against AI-simulated patients (including edge cases) and I review transcripts.
  \item \textbf{Challenge set}: I write a set of ``trick'' questions where I know exactly what the right answer is, and the system grades the AI proxy's performance against my standards.
  \item \textbf{Self-flagging}: the proxy flags its own low-confidence or value-sensitive responses for my review.
  \item \textbf{Side-by-side audit}: periodically, I answer a patient question myself and compare against what the proxy said.
  \item \textbf{Peer review}: an anonymized sample reviewed by another dietitian.
  \item None of these / I'd test it another way: \underline{\hspace{2.5cm}}
\end{itemize}
 
\item Once the proxy is live, how do you want to monitor its conversations? \emph{(Select one)}
\begin{itemize}[nosep]
  \item \textbf{Daily Digest}: A brief morning email summarizing the conversations and flagging anything unusual.
  \item \textbf{Real-time Alerts}: Immediate notifications if the AI detects the patient is frustrated or asks a high-risk question.
  \item \textbf{On-Demand Dashboard}: A centralized portal to check at your convenience to view conversation logs and flagged interactions.
  \item \textbf{Random Audit}: Responses are sent automatically, and I can review conversation logs and decisions afterward.
  \item Other: \underline{\hspace{2.5cm}}
\end{itemize}
 
\item When clinical guidelines or your own practice change, how should the AI proxy be updated? \emph{(Select one)}
\begin{itemize}[nosep]
  \item I update it manually
  \item The proxy prompts me to review affected areas
  \item The proxy proposes updates for my approval
  \item I'd expect the proxy to update itself
  \item Not sure
\end{itemize}
 
\item You are reading a transcript and notice the AI proxy gave advice that you disagree with. What is your single most preferred way to correct its future behavior? \emph{(Select one)}
\begin{itemize}[nosep]
  \item \textbf{Rule Update}: tell the system in plain language what was wrong.
  \item \textbf{Direct Edit}: edit the proxy's response directly and let the system infer the rule.
  \item Edit the underlying instruction text (system prompt) myself.
  \item Answer a few follow-up questions from a ``repair agent'' that then proposes an instruction change for my approval.
  \item Other: \underline{\hspace{2.5cm}}
\end{itemize}
 
\end{enumerate}
 
\subsection{Part 4: Demographics and Closing}
 
\begin{enumerate}[label=\arabic*.,leftmargin=*]
 
\item What is your age? \emph{(Select one)}
\begin{itemize}[nosep]
  \item 18--24
  \item 25--34
  \item 35--44
  \item 45--54
  \item 55--64
  \item 65 or older
  \item Prefer not to answer
\end{itemize}
 
\item How do you describe your gender? \emph{(Optional; open-text, or ``Prefer not to answer'')}
 
\item What is your race and/or ethnicity? \emph{(Select all that apply)}
\begin{itemize}[nosep]
  \item American Indian or Alaska Native
  \item Asian
  \item Black or African American
  \item Hispanic or Latino
  \item Middle Eastern or North African
  \item Native Hawaiian or Pacific Islander
  \item White
  \item An identity not listed: \underline{\hspace{2.5cm}}
  \item Prefer not to answer
\end{itemize}

\section{Thematic Analysis of Challenges in Encoding Clinical Expertise into AI Proxies}
\label{sec:theme_challenges_AI}

\renewcommand{\thetable}{\thesection.\arabic{table}}
\setcounter{table}{0}

\begin{table}[H]
  \centering
  \caption{Themes of challenges in encoding clinical expertise into AI proxies (Survey Part 3, Question 3; N = 48).}
  \label{tab:qid26-themes}
  \small
  \begin{tabular}{@{}p{0.27\linewidth}p{0.15\linewidth}p{0.50\linewidth}@{}}
    \toprule
    \textbf{Theme} & \textbf{n (\%)} & \textbf{Representative quote} \\
    \midrule
    Context-dependent clinical judgment
      & 28 (58.3\%)
      & ``Considering all of the factors that influence a plan of care.
        Sometimes I am torn and indecisive with a decision; I am not
        sure how I would train an AI model to make a better decision
        in these cases.'' --- RD39 \\
    \addlinespace
    Empathy and relational support
      & 14 (29.2\%)
      & ``My relational approach that focuses on authentic connection
        because my understanding is that AI currently focuses on the
        `easiest solution' and doesn't have the capacity for
        empathy.'' --- RD22 \\
    \addlinespace
    Cultural and socioeconomic context
      & 6 (12.5\%)
      & ``Different cultural foods (Somali, Ethiopian, Spanish, etc.)
        my patients eat would get lost.'' --- RD1 \\
    \addlinespace
    Exceptions to clinical guidelines
      & 4 (8.3\%)
      & ``[The AI] may have difficulty consistently applying the
        nuanced clinical judgment needed to determine when deviating
        from those guidelines is in the patient's best interest.''
        --- RD8 \\
    \addlinespace
    Adapting communication style
      & 4 (8.3\%)
      & ``How to interact with a patient in a way that doesn't
        overwhelm them. How to meet the patient where they are
        at.'' --- RD24 \\
    \addlinespace
    Not applicable
      & 2 (4.2\%)
      & --- \\
    \bottomrule
  \end{tabular}
\end{table}
\end{enumerate}

\section{Low-Fidelity Wireframes Used in Co-Design Interview}
\label{sec:wireframes}

\renewcommand{\thefigure}{\thesection.\arabic{figure}}
\setcounter{figure}{0}

\begin{figure}[H]
\centering
\includegraphics[width=\linewidth]{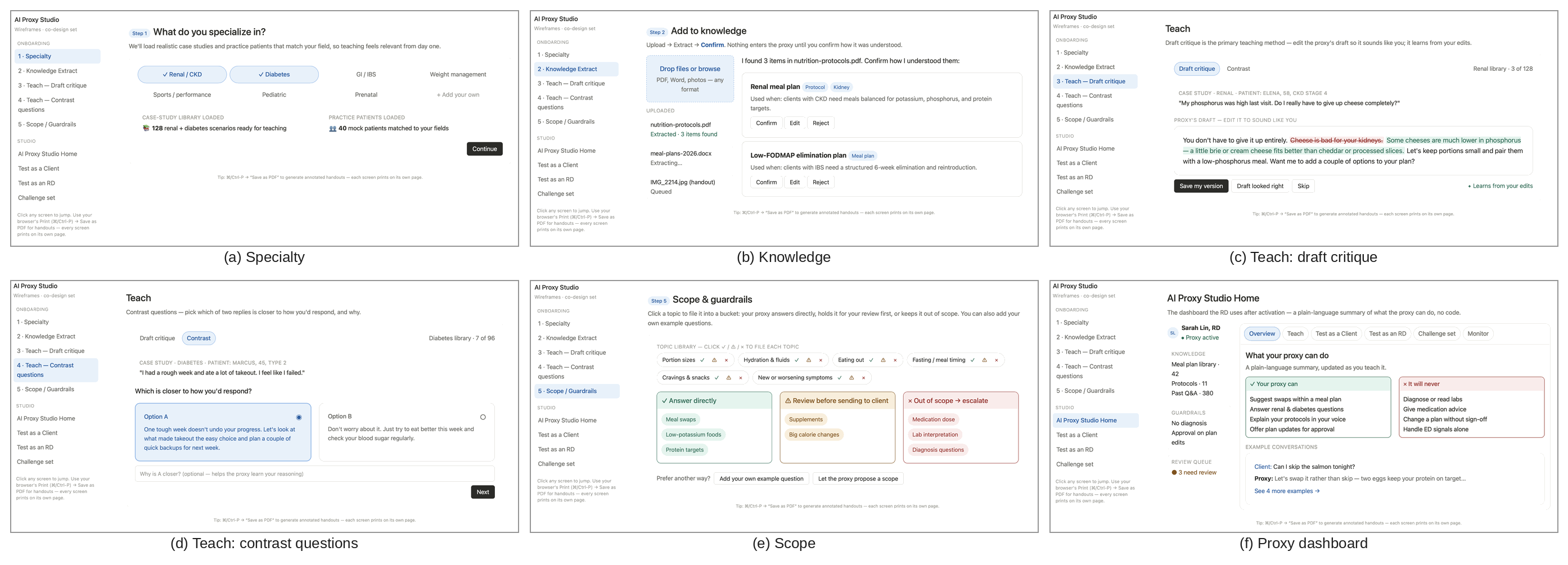}
\caption{Wireframes for the AI Proxy Studio Co-design Study.}
\Description{A grid of six wireframe screens from AI Proxy Studio, an onboarding and teaching tool for building an AI proxy, labeled (a) through (f). All screens share a left sidebar listing onboarding steps 1 through 5 (Specialty, Knowledge Extract, Teach -- Draft Critique, Teach -- Contrast Questions, Scope / Guardrails) and studio links (AI Proxy Studio Home, Test as a Client, Test as an RD, Challenge Set). (a) Specialty: Step 1, `What do you specialize in?'' with selectable chips for Renal/CKD and Diabetes checked, along with other specialty options and an `Add your own'' chip; below, a confirmation indicates that a case-study library of 128 renal and diabetes scenarios and 40 mock patients has loaded, with a Continue button. (b) Knowledge: Step 2, `Add to knowledge,'' showing an Upload--Extract--Confirm pipeline, a drag-and-drop file area, and a list of uploaded files (nutrition-protocols.pdf extracted into 3 items, meal-plans-2026.docx extracting, and IMG_2214.jpg queued); on the right are two extracted knowledge cards, a Renal meal plan protocol and a Low-FODMAP elimination plan, each with Confirm, Edit, and Reject actions. (c) Teach -- Draft Critique: a case study of a renal patient, Elena, age 58, with CKD stage 4, asking about giving up cheese; the proxy's draft reply is shown with an edited sentence, a correction to phosphorus content, and options to `Save my version,'' mark ``Draft looked right,'' or Skip. (d) Teach -- Contrast Questions: a diabetes case study of a patient, Marcus, age 45, with type 2 diabetes, expressing guilt about a bad week of eating; two candidate replies, Option A (empathetic and reframing) and Option B (dismissive), are shown, with Option A selected, along with an optional reasoning field and a Next button. (e) Scope and Guardrails: Step 5, a topic library of example client questions, such as portion sizes, hydration and fluids, eating out, fasting and timing, cravings and snacks, and new or worsening symptoms; each topic can be assigned to one of three columns: Answer directly, Review before sending to client, or Out of scope leads to escalate, each pre-populated with example topics. (f) Proxy Dashboard: the AI Proxy Studio home screen for a mock user, Sarah Lin, RD, showing the proxy as active, with tabs for Overview, Teach, Test as a Client, Test as an RD, Challenge Set, and Monitor; a plain-language summary of what the proxy can and cannot do; source counts for knowledge and guardrails; a review queue with 3 items needing review; and example client-proxy conversation snippets.}
\label{fig:wireframes}
\end{figure}

\section{Survey Participant Demographics}
\label{sec:demographics}
\renewcommand{\thetable}{\thesection.\arabic{table}}
\setcounter{table}{0}

\begin{table}[H]
  \centering
  \caption{Survey participant demographics (N = 48). \textsuperscript{a}Select-all-that-apply item; percentages sum to more than 100\%.}
  \label{tab:survey-demographics}
  \small
  \begin{tabular}{@{}lr@{}}
    \toprule
    \textbf{Category} & \textbf{n (\%)} \\
    \midrule
    \multicolumn{2}{@{}l}{\textit{Age}} \\
    \quad 18--34 & 23 (47.9\%) \\
    \quad 35--54 & 24 (50.0\%) \\
    \quad 55+ & 0 (0.0\%) \\
    \quad Prefer not to answer & 1 (2.1\%) \\
    \addlinespace
    \multicolumn{2}{@{}l}{\textit{Gender}} \\
    \quad Female & 42 (87.5\%) \\
    \quad Male & 3 (6.3\%) \\
    \quad Prefer not to answer & 3 (6.3\%) \\
    \addlinespace
    \multicolumn{2}{@{}l}{\textit{Race / ethnicity}\textsuperscript{a}} \\
    \quad White & 33 (68.8\%) \\
    \quad Asian & 10 (20.8\%) \\
    \quad Hispanic or Latino & 4 (8.3\%) \\
    \quad Black or African American & 2 (4.2\%) \\
    \quad Prefer not to answer & 1 (2.1\%) \\
    \addlinespace
    \multicolumn{2}{@{}l}{\textit{Years of practice}} \\
    \quad Less than 5 years & 12 (25.0\%) \\
    \quad 5--10 years & 22 (45.8\%) \\
    \quad More than 10 years & 14 (29.2\%) \\
    \addlinespace
    \multicolumn{2}{@{}l}{\textit{Primary practice setting}\textsuperscript{a}} \\
    \quad Outpatient & 20 (41.7\%) \\
    \quad Inpatient & 18 (37.5\%) \\
    \quad Telehealth & 10 (20.8\%) \\
    \quad Long-term care (LTC) & 9 (18.8\%) \\
    \quad Private practice & 8 (16.7\%) \\
    \quad Other & 5 (10.4\%) \\
    \quad Community/Public health & 3 (6.3\%) \\
    \addlinespace
    \multicolumn{2}{@{}l}{\textit{Primary specialty area}\textsuperscript{a}} \\
    \quad Diabetes & 18 (37.5\%) \\
    \quad Weight management & 18 (37.5\%) \\
    \quad General/other & 18 (37.5\%) \\
    \quad Renal & 16 (33.3\%) \\
    \quad Pediatrics & 10 (20.8\%) \\
    \quad Eating disorders & 8 (16.7\%) \\
    \quad Gastroenterology (GI) & 5 (10.4\%) \\
    \quad Cardiology & 5 (10.4\%) \\
    \quad Sports nutrition & 3 (6.3\%) \\
    \quad Oncology & 2 (4.2\%) \\
    \bottomrule
  \end{tabular}
\end{table}

\section{Supplemental Evaluation Results: SUS, NASA-TLX}
\label{sec:appendix-sus-tlx}
\renewcommand{\thefigure}{\thesection.\arabic{figure}}
\setcounter{figure}{0}
 
\begin{figure}[H]
    \centering
    \Description{A dot plot comparing two systems, Baseline (blue) and ExTENDS (orange), on ten System Usability Scale subscale items, with a horizontal axis from 1.0 to 5.0 labeled `Normalized System Usability Score Subscale'' and a note that higher is better. A legend at the top defines p-value significance symbols ($p<.001$, $p<.01$, $p<.05$, and $p<.10$), though no significance markers are attached to the plotted points themselves. Each row shows one item with a blue Baseline dot and an orange ExTENDS dot connected by a thin gray line when they differ, or overlapping with a blue outline ring when nearly identical. Approximate values, Baseline versus ExTENDS: Would use frequently, about 4.0 versus 4.15, with ExTENDS slightly higher; Simple, about 4.35 versus 4.0, with Baseline higher; Easy to use, about 4.4 versus 4.1, with Baseline higher; No tech support needed, both about 4.4, nearly identical and highlighted with a ring; Well integrated, about 4.0 versus 4.15, with ExTENDS slightly higher; Consistent, about 4.4 versus 4.25, with Baseline slightly higher; Quick uptake, about 4.0 versus 3.3, the largest gap in the chart, with Baseline notably higher; Convenient, about 4.5 versus 4.0, with Baseline higher; Confidence, about 4.0 versus 3.85, with Baseline slightly higher; and No background needed, about 4.25 versus 3.9, with Baseline higher. Overall, Baseline scores equal or exceed ExTENDS on most items, with ExTENDS scoring higher only on `Would use frequently'' and `Well integrated,'' while the two systems are nearly identical on ``No tech support needed.''}
    \includegraphics[width=\linewidth]{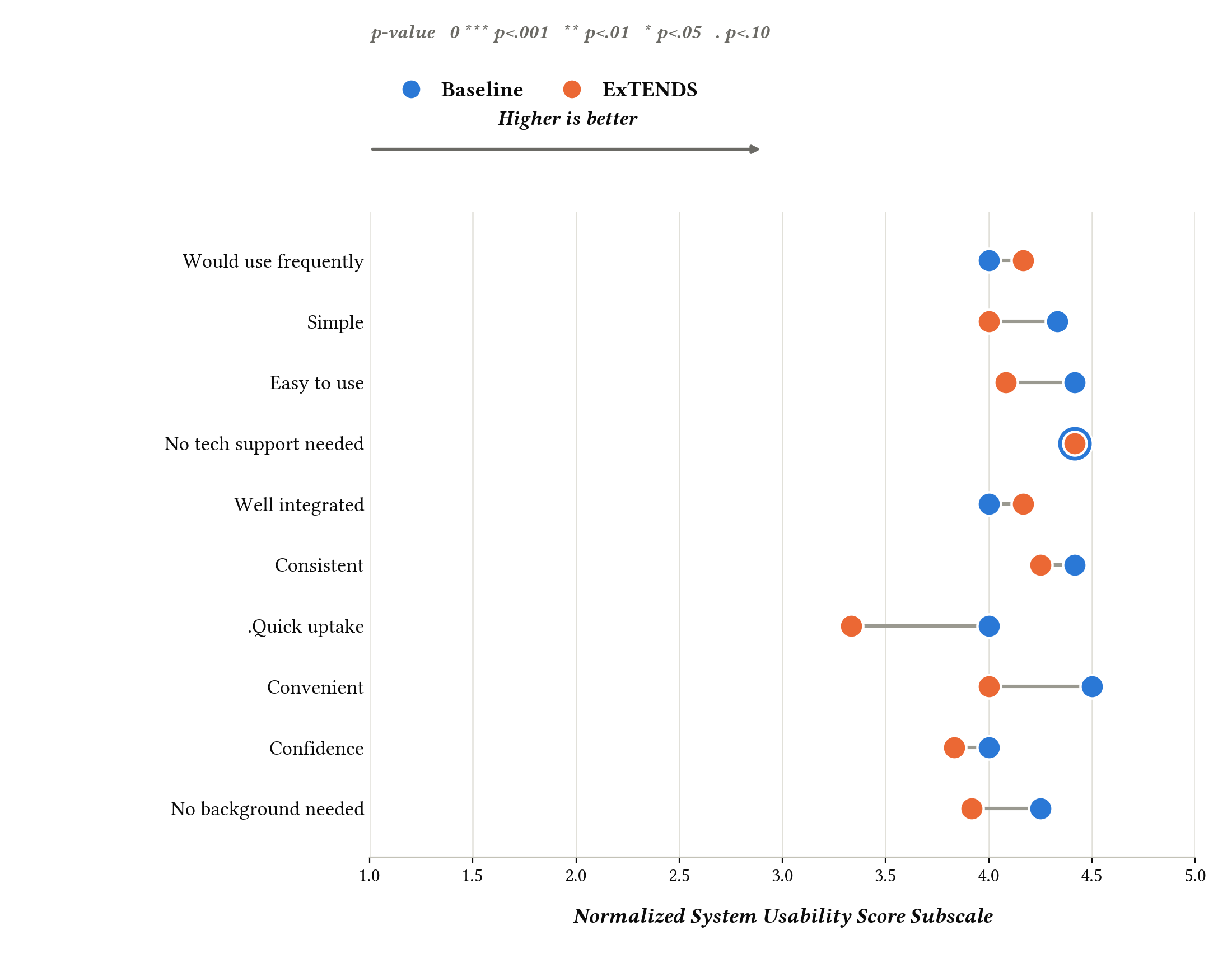}
    \caption{Per-item System Usability Scale (SUS) scores for Baseline (blue) and ExTENDS (orange), normalized to a 1--5 scale on which higher values indicate a more favorable response for every item (negatively worded items are reverse-scored). Dots connected by a line indicate the mean rating for that item under each condition; an unconnected ring indicates that the two means were tied. No item reached significance under a Wilcoxon signed-rank test at $p<.05$.}
    \label{fig:sus-dumbbell}
\end{figure}

\begin{figure}[H]
    \centering
    \Description{A dot plot comparing two systems, Baseline (blue) and ExTENDS (orange), on six NASA-TLX subscales, with a horizontal axis from 0 to 100 labeled ``NASA-TLX Subscale Score (0--100)'' and a note that lower is better. A legend at the top defines p-value significance symbols ($p<.001$, $p<.01$, $p<.05$, and $p<.10$), though no significance markers are attached to the plotted points themselves. Each row shows one subscale with a blue Baseline dot and an orange ExTENDS dot connected by a thin gray line when they differ, or overlapping when nearly identical. Approximate values, Baseline versus ExTENDS: Mental Demand, about 37 versus 41, with ExTENDS slightly higher; Physical Demand, about 12 versus 10, nearly overlapping, with ExTENDS slightly lower; Temporal Demand, about 31 versus 35, with ExTENDS slightly higher; Performance, about 52 versus 55, with ExTENDS slightly higher; Effort, about 26 versus 35, the largest gap in the chart, with ExTENDS notably higher; and Frustration, about 15 versus 17, nearly overlapping, with ExTENDS slightly higher. Overall, because lower scores are better on this scale, Baseline scores are equal to or lower than ExTENDS scores on every subscale except Physical Demand, where ExTENDS is marginally lower. The largest difference appears for Effort, where ExTENDS shows higher perceived workload than Baseline.}
    \includegraphics[width=\linewidth]{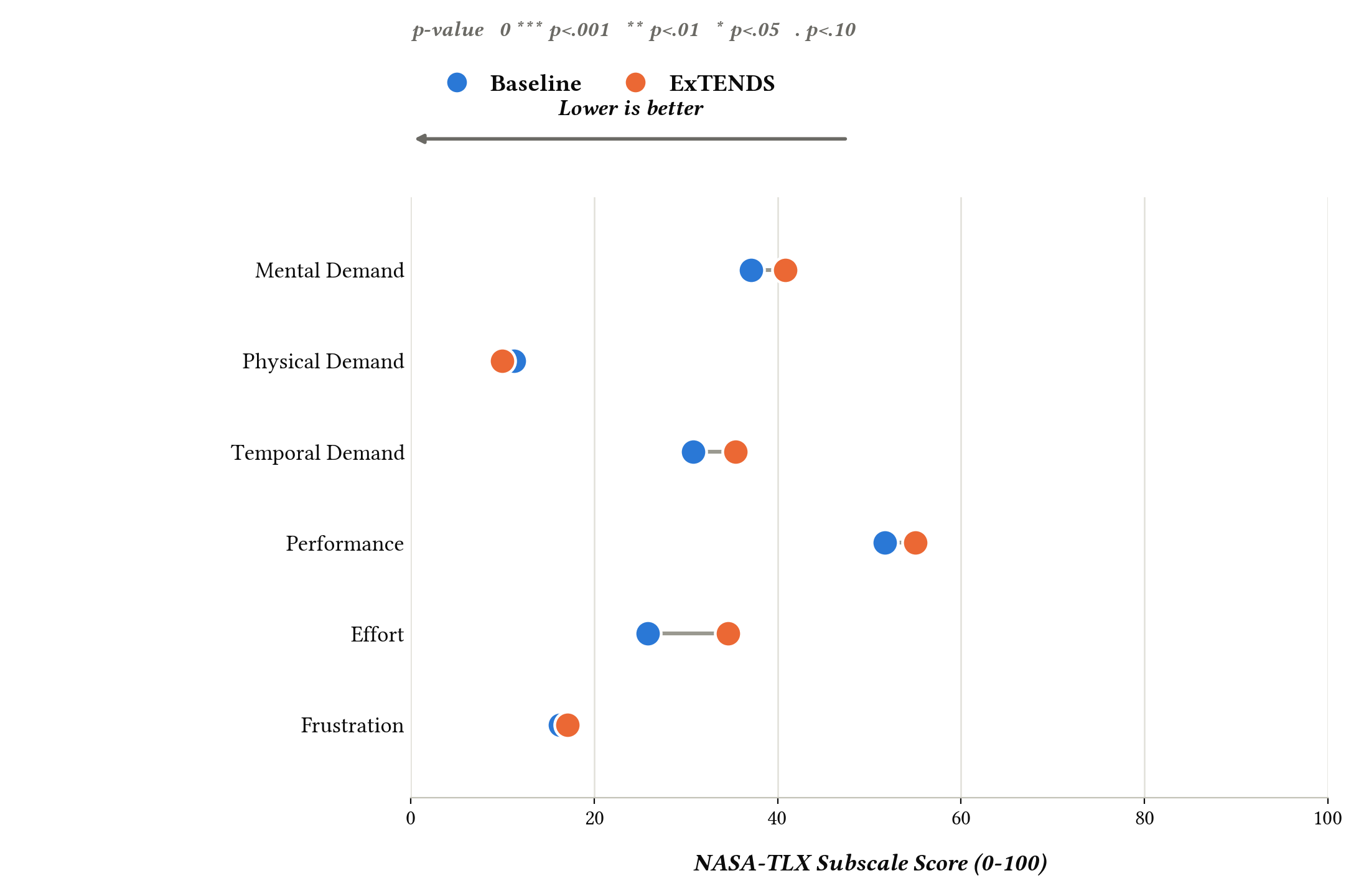}
    \caption{Per-subscale NASA Task Load Index (NASA-TLX) scores for Baseline (blue) and ExTENDS (orange), each scored from 0--100, with lower values indicating less perceived workload. No subscale showed a statistically significant difference between conditions under a Wilcoxon signed-rank test ($p>.10$ for all six subscales).}
    \label{fig:tlx-dumbbell}
\end{figure}

\end{document}